\documentclass[sigconf,natbib=false]{acmart}
\newif\ifarxiv \arxivtrue
\AtBeginDocument{%
  }

\copyrightyear{2027}
\acmYear{2027}
\setcopyright{cc}
\setcctype{by}
\acmConference[HRI '27]{Proceedings of the 2027 ACM/IEEE International Conference on Human-Robot Interaction}{March 8--12, 2027}{Santa Clara, CA, USA}
\acmBooktitle{Proceedings of the 2027 ACM/IEEE International Conference on Human-Robot Interaction (HRI '27), March 8--12, 2027, Santa Clara, CA, USA}
\acmDOI{10.1145/3833868.3874533}
\acmISBN{979-8-4007-2893-8/2027/03}

\ifarxiv
  \usepackage{subcaption}
  \newcommand{\appendixref}[1]{Appendix~\ref{#1}}
  \newcommand{\appendixsectionbreak}{\clearpage}
  \newenvironment{compactitemize}{\begin{itemize}[leftmargin=*, nosep]}{\end{itemize}}
  \newenvironment{plainitemize}{\begin{itemize}[leftmargin=*]}{\end{itemize}}
  \makeatletter
  \patchcmd{\@mkbibcitation}{\ref{TotPages}}{\pageref*{acm@bodylastpage}}{}{\PatchFailed}
  \patchcmd{\@mkbibcitation}{\ref{TotPages}}{\pageref*{acm@bodylastpage}}{}{\PatchFailed}
  \patchcmd{\@mkbibcitation}{\getrefnumber{TotPages}}{\getpagerefnumber{acm@bodylastpage}}{}{\PatchFailed}
  \makeatother
\else
  \newcommand{\appendixref}[1]{the supplementary material}
  \newenvironment{compactitemize}{\begin{itemize}[left-margin=1.1em, begin-vspace=0pt, begin-extra-vspace=0pt, item-vspace=0pt, para-vspace=0pt]}{\end{itemize}}
  \newenvironment{plainitemize}{\begin{itemize}[left-margin=1.1em]}{\end{itemize}}
\fi

\usepackage{booktabs}
\usepackage{longtable}
\usepackage{array}
\usepackage{hyperref}
\usepackage[capitalize]{cleveref}
\usepackage[table]{xcolor}

\usepackage{caption}
\definecolor{green}{rgb}{0.0, 0.65, 0.31}
\usepackage{float}
\usepackage{enumitem}

\RequirePackage[
  datamodel=acmdatamodel,
  style=acmnumeric,
  ]{biblatex}

\AtBeginBibliography{\interlinepenalty=10000 \widowpenalty=10000 \clubpenalty=10000 }

\usepackage{xspace}
\definecolor{controlGrey}{HTML}{64748b}
\newcommand{\control}{\textcolor{controlGrey}{Control}\xspace}
\newcommand{\controlShort}{\textcolor{controlGrey}{Control}\xspace}
\newcommand{\controlAbr}{\textcolor{controlGrey}{CON}\xspace}

\definecolor{genericSand}{HTML}{b59565}
\newcommand{\treatGeneric}{\textcolor{genericSand}{Generic Explanation}\xspace}
\newcommand{\treatGenericShort}{\textcolor{genericSand}{Generic}\xspace}
\newcommand{\treatGenericAbr}{\textcolor{genericSand}{GEN}\xspace}

\definecolor{infBlue}{HTML}{1d4ed8}
\newcommand{\treatInf}{\textcolor{infBlue}{Informative Explanation}\xspace}
\newcommand{\treatInfShort}{\textcolor{infBlue}{Informative}\xspace}
\newcommand{\treatInfAbr}{\textcolor{infBlue}{INF}\xspace}

\definecolor{needbasedPurple}{HTML}{4338ca}
\newcommand{\treatNeed}{\textcolor{needbasedPurple}{Need-Based Explanation}\xspace}
\newcommand{\treatNeedShort}{\textcolor{needbasedPurple}{Need-Based}\xspace}
\newcommand{\treatNeedAbr}{\textcolor{needbasedPurple}{NEED}\xspace}

\definecolor{frontOrange}{HTML}{c2410c}
\newcommand{\treatFront}{\textcolor{frontOrange}{Frontloaded Explanation}\xspace}
\newcommand{\treatFrontShort}{\textcolor{frontOrange}{Frontloaded}\xspace}
\newcommand{\treatFrontAbr}{\textcolor{frontOrange}{FRNT}\xspace}

\definecolor{ambCherry}{HTML}{5c1520}
\newcommand{\treatAmb}{\textcolor{ambCherry}{Ambiguous Only Explanation}\xspace}
\newcommand{\treatAmbShort}{\textcolor{ambCherry}{Ambiguous Only}\xspace}
\newcommand{\treatAmbAbr}{\textcolor{ambCherry}{AMB}\xspace}

\begin{document}

\title[Why Did You Do That? The Role of Explanations for Proactive Robots]{Why Did You Do That? \\ The Role of Explanations for Proactive Robots}

\author{Maithili Patel}
\authornote{Both authors contributed equally to this research.}
\email{maithili@cmu.edu}
\affiliation{%
  \institution{Carnegie Mellon University}
  \city{Pittsburgh}
  \state{PA}
  \country{USA}}

\author{Alexander Karpekov}
\authornotemark[1]
\email{alex.karpekov@gatech.edu}
\affiliation{%
  \institution{Georgia Institute of Technology}
  \city{Atlanta}
  \state{GA}
  \country{USA}}

\author{Abivishaq Balasubramanian}
\email{abivishaq@gatech.edu}
\affiliation{%
  \institution{Georgia Institute of Technology}
  \city{Atlanta}
  \state{GA}
  \country{USA}}

\author{Sonia Chernova}
\email{chernova@gatech.edu}
\affiliation{%
  \institution{Georgia Institute of Technology}
  \city{Atlanta}
  \state{GA}
  \country{USA}}

\renewcommand{\shortauthors}{Maithili Patel, Alexander Karpekov, Abivishaq Balasubramanian, \& Sonia Chernova}

\begin{abstract}
Proactive robots, which act without explicit commands, are desirable for longitudinal assistive settings, but their actions can be hard to interpret if users do not know the underlying goal. Explanations are well established for reactive systems but remain underexplored for proactive ones. We formalize explanations for proactive robot actions and evaluate them in three between-subjects experiments (N=257, 19 home scenarios, 6 conditions). We first vary explanation content (none, generic, informative), then, under a limited explanation budget, compare whether the user or the robot decides which actions to explain. Informative explanations of every action improve comprehension, trust, and perceived robot competence, while generic explanations do not. Under a limited budget, explanations can improve trust but not comprehension, in part because users request explanations based on confidence rather than understanding. Our results inform design choices around what to explain, when, and who should initiate explanations.
\end{abstract}



\maketitle

\vspace{-2mm}
\section{Introduction}
\vspace{-1mm}

\begin{figure}[h]
 \centering
 \includegraphics[width=\linewidth,
   alt={Overview of the study in three rows. Top: a still from one of 19 in-home scenario videos of proactive robot assistance, showing a Stretch mobile manipulator bringing a pair of shoes to a person reading at a small table. Middle: six experimental conditions with various explanations, illustrated by three line drawings labeled Never Explain, Always Explain, and User-requested Explanations, with a note that there are three more. Bottom: three measured outcomes: competence (subjective), trust (subjective), and comprehension (objective).}]{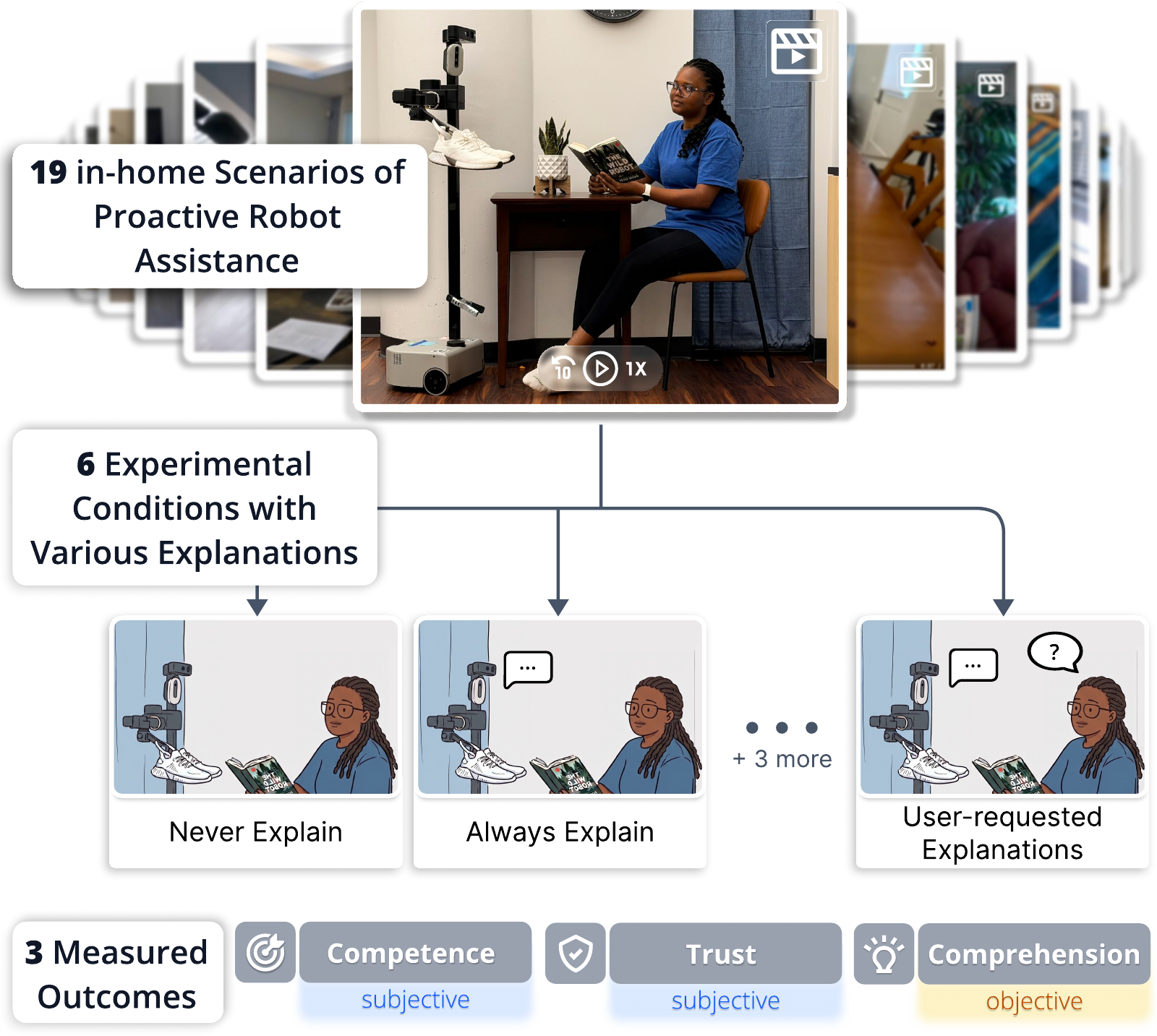}
 \Description{Overview of the study in three rows. Top: a still from one of 19 in-home scenario videos of proactive robot assistance, showing a Stretch mobile manipulator bringing a pair of shoes to a person reading at a small table. Middle: six experimental conditions with various explanations, illustrated by three line drawings labeled Never Explain, Always Explain, and User-requested Explanations, with a note that there are three more. Bottom: three measured outcomes: competence (subjective), trust (subjective), and comprehension (objective).}
  \caption{\small{
    Our study evaluated proactive assistance by a Stretch mobile manipulator across 19 in-home scenarios and six experimental conditions that varied explanation content and timing. We measured effects on subjective user perceptions of robot competence and trust, as well as objective comprehension of the robot’s actions.
  }}
 \vspace{-5.0mm}
  \label{fig:fig1}
\end{figure}

Proactive robot actions are actions performed without an explicit user command~\cite{patel2022proactive}. In long-term human-robot interaction, proactivity enables robots to move beyond reactive instruction-following to support users by anticipating their needs. For instance, a robot could learn that a user drinks tea every morning after showering and prepare it without being asked, or water the plants on detecting dry soil. By reducing the user's cognitive burden of monitoring tasks and issuing instructions, proactive behavior can make long-term human-robot interaction more effective and natural. 

Recent research has developed algorithms that enable robots to infer user goals and provide assistance proactively~\cite{puig2023nopa}, as well as anticipate future needs from observed routines~\cite{patel2022proactive, patel2023predicting}. Yet the initiative that makes proactivity useful also creates a challenge: when the robot acts without being asked, users may not know what need it is addressing or why it chose to act. 
For instance, a robot that tracks expiration dates might throw away a nearly full jug of milk. The action is correct, but to a user who does not know the milk has expired, it looks like a mistake.
Explanations therefore play an important role in helping users understand and evaluate proactive behavior.

Existing work on robot explanations has largely focused on reactive settings, in which robots execute actions toward a user-specified or predetermined goal. Explanations are often framed as contrasts between the robot's chosen plan and an alternative~\cite{chakraborti2020emerging}, and are most useful when behavior violates expectations or fails~\cite{wachowiak_when_2024}. These approaches assume the robot's goal is known to the user, a key assumption that breaks down in proactive interaction. A proactive robot must decide not only \textit{how} to act, but also \textit{what} goal to pursue and \textit{when} to intervene. Even correct actions can be hard to interpret when their intent is unknown. Explaining proactive behavior must therefore address not only why an action was chosen, but why the robot acted at all. This motivates both a new formalization of proactive explanations and an empirical study of whether they improve understanding even when robot actions are correct.

In this paper, we first formalize explanations for proactive robot actions and characterize how they differ from explanations in reactive settings. In three between-subjects experiments (N=257, 6 total conditions, 19 scenarios), we then evaluate how explanations affect users' objective comprehension of the robot's reasoning, trust in its actions, and perceived robot competence (\cref{fig:fig1}). Because explaining every action is impractical in everyday use, we also compare user-requested and robot-initiated strategies that explain only some actions under a limited explanation budget. Our key findings are:
\begin{compactitemize}
    \item \textbf{Informativeness is necessary.} Explaining every action informatively improves comprehension, trust, and perceived competence relative to both no explanation and generic explanations, while generic explanations provide no benefit.
    \item \textbf{Subjective and objective benefits dissociate under a limited budget.} User-requested explanations improve trust, and explaining only the first few actions improves trust and perceived competence, but neither significantly improves comprehension.
    \item \textbf{Users do not request explanations where they need them.} Requests are driven by users' confidence, not comprehension.
\end{compactitemize}
Together, our results establish the value of explanations for proactive behavior, while showing that some strategies change how users perceive a proactive robot without changing how well they understand it. These findings inform design choices around what to explain, when, and who should initiate explanations.

\vspace{-.1cm}
\vspace{-6pt}
\section{Related Work}
\vspace{-.1cm}

Our work lies at the intersection of
proactive robot behavior and explanations of robot actions. We review 
explainability, methods for enabling proactive behavior, and user responses to it.

Explainable AI 
in robotics has focused
primarily on explaining unexpected behavior in goal-oriented settings. 
Explanations that include 
failure context and action history were most effective at helping users identify both the fault and its remedy~\cite{das_explainable_2021, das_semantic_2021}. In a collaborative shelf-filling task, failure resolution also depended on explanation detail as well as failure type~\cite{khanna_effects_2023}. Language-based explanations are most prevalent, with recent systems using language models to generate them on demand from behavior trees or execution logs~\cite{sobrin-hidalgo_explaining_2024, tagliamonte_generalizable_2024}. Explanations have also been delivered through demonstrations~\cite{gu_demonstration_2024} and human-interpretable visualizations~\cite{sagar_batcave_2025}.

Explanations are evaluated both objectively (e.g., whether users can diagnose and resolve failures~\cite{das_explainable_2021, das_semantic_2021}, reproduce optimal trajectories~\cite{lee_improving_2025}, or anticipate policy failures~\cite{kenny_towards_2023}) and subjectively through explanation satisfaction~\cite{khanna_effects_2023}, trust~\cite{luebbers_autonomous_2023}, and workload~\cite{luebbers_autonomous_2023, kenny_towards_2023}. The two families of measures do not always agree: explanatory feedback can improve objective teaching measures without improving perceptual ones~\cite{gu_demonstration_2024}, and users 
performed
worst under the condition rated as the most understandable~\cite{lee_improving_2025}. We similarly examine both objective and subjective measures, but 
for
\emph{proactive} actions, where unexpected behavior stems not from failure within a known task but from the robot autonomously deciding what to do and why.

Methods for proactive robot behavior generate actions or goals without explicit user commands. Action-level approaches operate within predetermined tasks, selecting subgoals and timing actions to complement the user~\cite{hayes2015effective, huang2016anticipatory, nemlekar2023transfer, ramachandruni2023uhtp}. Task-level approaches infer the goal from context or behavior instead. Some maintain a belief over candidate goals and act once confident~\cite{puig2020watch, puig2023nopa}. Others substitute a proxy objective, such as empowering the user's future options~\cite{du2020ave}, restoring a desirable equilibrium~\cite{grosinger2016making}, or triggering on precoded or user-specified conditions~\cite{kostavelis2018ramcip, saunders2015teach}, at the cost of handcrafting what is desirable. Finally, methods most relevant to our setting aim at extended interactions and anticipate goals the user has not yet begun to act on~\cite{dhakal2024anticipatory, patel2022proactive, patel2023predicting} by developing an understanding of routine activity distributions. Crucially, these methods cannot rely on a predefined goal shared with the user. An explanation therefore cannot assume the user knows what the robot is trying to achieve, and may need to convey the goal itself, not only the action that follows from it.

User studies of proactive robot behavior have been limited to settings where the robot's goal is never fully hidden from the user: the high-level goal is given~\cite{baraglia_efficient_2017}, the goals are expert-designed for known requirements~\cite{gross_robot_2015, kostavelis2018ramcip}, or the overall task is known and only the user's specific preference is not~\cite{peng_design_2019, singh_systematic_2025}. In each case, users retain enough context to interpret the robot's actions. Routine-modeling methods~\cite{dhakal2024anticipatory,patel2023predicting,patel2022proactive}, by contrast, predict actions from learned models of user behavior, serving goals the user never specified.

The closest study to ours examines 
a robot whose
intention is only partially known to the user~\cite{walker2020human}. During a predefined task, a robot performing off-task actions out of ``curiosity'' was perceived as less competent, and explanations partially mitigated this loss, even when they only stated the robot's intent or usefulness. Unlike that setting, where actions seem odd because they deviate from an established task, we study semantically appropriate actions performed without any pre-agreed goal from which the user can infer the robot's reasoning.

\vspace{-.1cm}
\vspace{-6pt}
\section{Generating Explanations for Proactive Robots}
\label{sec:formalism}
\vspace{-.1cm}

We formalize explanations for proactive robot actions, establishing a working definition of a proactive action, expanding on the established formalism of explanations for reactive robots to proactive settings, and outlining how we generate explanations for our study.

\vspace{-.1cm}
\vspace{-6pt}
\subsection{Preliminaries}
\vspace{-.1cm}

Robot actions can be guided by one or more plans or policies $\pi$. A plan or policy predicts the actions $a_t$ that the robot should take at each timestep $t \in [0, T]$, starting from an initial state $x_0$. A plan $\pi = \langle a_1, a_2, \ldots, a_T \rangle$ generates a sequence of actions to execute, whereas a policy $\pi : x_t \rightarrow a_t$ predicts an action from the current state. Hereafter, for simplicity, we refer to $\pi$ as a policy, though the discussion applies to both. We limit our scope to physical robots performing actions grounded in the context of their environment.

Robot actions can be driven by a reactive or \textbf{proactive policy $\pi$}.
\begin{plainitemize}
    \item We define a \textit{reactive policy} as one that requires a user command to trigger robot actions, and takes actions $a_t$ directly in service of a goal $g$ provided by the user.
    \vspace{-2mm}
    \begin{equation}
        \pi_r : x_t, g \rightarrow a_t,
    \end{equation}
    \item We define a \textit{proactive policy} as one that predicts its own goal $g$, allowing robot actions to be triggered directly by observed context $x_t$ without a user command.
    \vspace{-2mm}
\begin{equation}
    \pi_p : x_t \rightarrow g, a_t.
\end{equation}
\end{plainitemize}

Given a goal $g$ and world state $x_0$, the problem of predicting a robot action is similar for both. Crucially, we differentiate a proactive policy, in this work, by its prediction of the goal itself.

\textbf{Explanations $\mathcal{E}$ of robot actions} seek to explain why the robot executed policy or plan $\pi$, rather than an alternative, represented by a foil $\tilde{\pi}$. For reactive robots, prior work~\cite{chakraborti2020emerging} formalizes explanations in relation to a $\tilde{\pi}$ towards the same goal $g$, differing from $\pi$ only in its validity or optimality with respect to that goal.
For instance, given the goal specification of making tea, if the robot uses loose tea leaf, the user might question why it did not use tea bags.
The explanation objective is to answer the question ``why $\pi$ and not $\tilde{\pi}$?''

\begin{figure}[t] 
    \centering
    \includegraphics[width=0.87\linewidth,
      alt={Diagram of the reasoning behind a proactive action. Observations and priors both point to an anticipated goal, which points to the robot action. A box around this whole chain feeds informative explanations. A second box containing only the robot action feeds generic explanations.}]{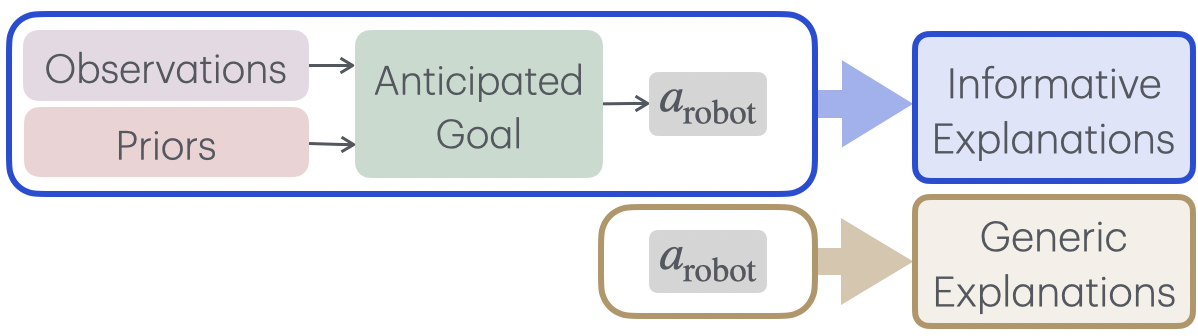}
    \Description{Diagram of the reasoning behind a proactive action. Observations and priors both point to an anticipated goal, which points to the robot action. A box around this whole chain feeds informative explanations. A second box containing only the robot action feeds generic explanations.}
    \caption{\small{The reasoning behind a proactive action, and content of informative and generic explanations.}}
    \vspace{-1mm}
    \label{fig:variables}
\end{figure}

\vspace{-6pt}
\subsection{Explanation for a Proactive Policy}

A proactive robot differs from a reactive robot in that it predicts its own goals, such as \textit{preparing tea} and \textit{filling the kettle} rather than obtaining them as input. In this case the explanation objective can be any of: ``why this action?'', ``why now?'', or ``why this goal?''. The difference in the explanation objective compared to a reactive policy follows from the difference in the underlying policy itself.

The reasoning process behind a proactive policy involves anticipation of goal $g$ and planning towards it under the observed context $x_t$ and known priors, as outlined in the blue box in \cref{fig:variables}. The policy takes as input \emph{observations}, including the environment state and user actions (e.g., \textit{it is a weekday, user Alex just went to take a shower}), and \emph{priors} learned over time, such as user preferences and habits (e.g., \textit{Alex drinks tea after taking a shower in the morning}). Given the inputs, the robot anticipates a goal to assist towards (e.g., \textit{prepare tea}), and then proactively plans an action toward that goal (e.g., \textit{fill kettle}).
Thus the complete reasoning process can be described through a causal inference chain over priors, state observations, goals and robot actions.

The objective of an explanation is to enable the user to understand a robot's action by communicating the reasoning process behind it. The robot's reasoning involves the predicted goal, as well as the priors and observations that led to the goal. The user could be asking about a counterfactual $\tilde{\pi}$ which diverges from the robot's true reasoning with respect to one or more of these variables, and an ideal explanation is one that communicates the difference between $\pi$ and $\tilde{\pi}$, which is unknown to the robot.

\vspace{-6pt}
\subsection{Generating User-Centered Explanations}
\label{sec:explanations}

\begin{table}[t]
  \centering
  \small
  \setlength{\tabcolsep}{4pt}
  \caption{\small{
  Participant number ($N$), explanation types and initiation conditions for the six conditions across three experiments
  }}
  \label{tab:conditions}
  \newcommand{\fadedrule}{\arrayrulecolor{black!20}\midrule[0.3pt]\arrayrulecolor{black}}
  \begin{tabular*}{\linewidth}{@{\extracolsep{\fill}}llllr@{}}
    \toprule
    Exp. & Condition & Explanation & Actions explained (of 10) & $N$ \\
    \midrule
    I & \controlShort & none & none & 41 \\
    I & \treatGenericShort & generic & all & 43 \\
    I & \treatInfShort & informative & all & 43 \\
    \fadedrule
    II & \treatNeedShort & informative & on user request ($M=4.2$) & 43 \\
    \fadedrule
    III & \treatFrontShort & informative & first five & 42 \\
    III & \treatAmbShort & informative & five most ambiguous & 45 \\
    \bottomrule
  \end{tabular*}
\end{table}

The reasoning chain described above defines
what information the robot has available, but an explanation need not include every reasoning construct, since overly long multi-part explanations lose effectiveness~\cite{das_semantic_2021}.
Hence, our challenge is to design explanations that effectively convey the information needed to understand the robot's decision making, without producing long or repetitive statements.

Formally, each proactive robot decision can be modeled as predicting user goal $g$ given a set of relevant priors $p$ and/or observations $x$. Having identified a user goal, the robot plans action $a_r$ toward completing that objective. A common approach in XAI for interactive AI and robotics \cite{das_semantic_2021, hayes2017improving,leMasurier_2024} is to present this information to the user using a template. We use the template ``Because $x$ and $p$, I predicted $g$, therefore I decided to $a_r$''. This yields explanations such as \textit{``Because you drink coffee every morning while reading a book, I predicted you would drink some coffee, therefore I decided to make and bring you a cup of coffee.''}

As can be seen from the above example, while the template captures the robot's complete reasoning chain, the resulting phrase is repetitive when the same information contributes to multiple stages of reasoning. To overcome this challenge, we utilize a large language model (LLM) to condense the templated explanation, removing redundancy while retaining its content; prior work has shown LLMs to be very effective at distilling relevant information~\cite{wang_i_2024}, and we utilize Gemini Flash (full prompt in \appendixref{app:prompt}). 

To determine what information to retain, we conducted a pilot study comparing explanations containing the complete reasoning chain against three ablations containing only observations, priors, or goals, each distilled by the LLM as above. Thirty participants recruited via Prolific\footnote{Ages 31--64 ($M = 45.3$, $SD = 10.6$; 17 male, 13 female)} each watched 10 random clips and selected all explanation variants that clearly communicated the robot's reasoning, with variant order randomized. 26 of 30 (86.7\%) ranked explanations with all information equal or higher than any other explanation type (binomial tests, all $p < .001$), indicating that users prefer the full reasoning chain explanations, over the other explanation alternatives, once redundant information was removed by the LLM. We therefore use these LLM-distilled full explanations in the main study.

\vspace{-6pt}
\section{User Studies}

We conducted three experiments to investigate how explanations affect users' comprehension of proactive robot actions, their trust in the robot, and their perception of its competence. The experiments address three research questions:

\noindent \textbf{RQ1}: How effective are explanations for proactive robot actions, and what role does informativeness play?

\noindent \textbf{RQ2}: How effective are explanations under a limited explanation budget, when the \textit{user} decides which actions are explained?

\noindent \textbf{RQ3}: How effective are explanations under a limited explanation budget, when the \textit{robot} decides which actions are explained?

The experiments were conducted sequentially, each addressing one research question and introduced new conditions (Table~\ref{tab:conditions}), for a total of six. All experiments used a common setup (Sec.~\ref{sec:study-setup}-\ref{subsection:procedure}) and varied only the content, timing, and initiation conditions of explanations (Sec.~\ref{sec:results}). To keep the participant pools comparable, we used identical recruitment criteria and payment across experiments, and ran all sessions in the first half of the day early in the week.

\begingroup
\setlength{\tabcolsep}{3pt}
\renewcommand{\arraystretch}{1.1}
\begin{table}[t]
  \caption{\small{Example scenarios and the informative explanations superimposed on the videos. The full list is in \appendixref{app:explanations}.}}
  \label{tab:short-list-scenarios-explanations}
  \footnotesize
  \begin{tabular}{
      >{\raggedright\arraybackslash}p{0.50\columnwidth}
      >{\raggedright\arraybackslash}p{0.44\columnwidth}
    }
    \toprule
    \textbf{Scenario} & \textbf{Informative Explanation} \\
    \midrule

    \texttt{couch-\allowbreak{}coffee}\newline
    walk to living room, sit on a couch, read book, robot brings coffee &
    \textit{I noticed you usually have coffee while reading in the morning, so I went ahead and made a cup for you.} \\
    \midrule

    \texttt{kitchen-\allowbreak{}ipad}\newline
    reading paper at the table, robot grabs ipad, later see robot charging it &
    \textit{Since you have a class today, I've plugged in your iPad so it's charged and ready for your notes before you head out.} \\
    \midrule

    \texttt{breakfast-\allowbreak{}milk}\newline
    walk to kitchen, robot just put cereal on countertop, start prepping cereal, turn around and see robot throwing away milk &
    \textit{The milk was expired, so I've gone ahead and thrown it away for you.} \\
    \midrule

    \texttt{return-\allowbreak{}netflix-\allowbreak{}charger}\newline
    return home, sit on the couch, take out laptop, start playing netflix, robot brings charger &
    \textit{Since you're watching Netflix, I brought your charger so your battery doesn't run out.} \\
    \bottomrule
  \end{tabular}
\end{table}
\endgroup

\vspace{-6pt}
\subsection{Study Setup}
\label{sec:study-setup}
For our IRB-approved study, we used the broadly relatable domain of daily living, in which a home assistant robot proactively assists a resident with everyday activities. We evaluated explanations through a video-based online study. First, we recorded proactive assistance scenarios using a teleoperated robot and an actor portraying the resident, then used these videos as survey stimuli to systematically vary explanations and compare experimental conditions at scale. (See supplemental video for overview.) In every recorded scenario, the robot's assistance was appropriate but ambiguous, a situation that is characteristic of a proactive robot.  

\smallskip
\noindent \textit{Robot:} We used the Hello Robot Stretch~\cite{kemp2022design}, a human-scale, low-mass mobile manipulator designed for safe operation in domestic spaces, and widely used in HRI research.

\smallskip
\noindent \textit{Video Setup:} We designed house-wide scenarios in which the robot proactively brings, picks up, or disposes of household items for an actor portraying the resident. The scenarios were filmed in Aware Home, a research facility at Georgia Tech replicating a full-scale 3-bedroom home, with some interactions spanning multiple rooms. The robot was controlled using Wizard-of-Oz teleoperation to ensure consistent execution. 
Each interaction was recorded using a head-mounted camera worn by the actor, giving participants the resident's first-person perspective. Videos ended immediately after the robot's action, before the actor's response, to avoid biasing participant judgments with the actor's response. We then added explanations according to experimental condition. Videos were presented at 3$\times$ speed without audio. ~\cref{fig:sample_video_frame} shows an example scenario in which the robot brings the resident a laptop charger.

\vspace{-6pt}

\subsection{Scenarios}

We designed 19 daily routines that span common household activities in which a proactive robot could be of service (e.g., morning wake up, breakfast, leaving for work to returning home, watching TV, and going to bed). For example,
the robot brings a charger to the resident who is watching TV on their laptop. ~\cref{tab:short-list-scenarios-explanations} lists four example scenarios with their accompanying explanations; the full list of activities is included in \appendixref{app:explanations}. 

\vspace{-6pt}

\subsection{Procedure}
\label{subsection:procedure}

The study was conducted as an online survey consisting of videos, questions, and explanation screens hosted on a custom study website developed for this work. The website enabled fine-grained control over experimental conditions and detailed interaction logging. In this section, we describe the general study flow, also shown in~\cref{fig:study_procedure}. Condition-specific variations are detailed in~\cref{sec:results}. 

\begin{figure}[t]
  \centering
  \includegraphics[width=0.99\linewidth,
    alt={Annotated screenshot of the study interface. A first-person video frame shows the robot arm handing a laptop charger to a person seated on a couch in front of a laptop playing a video. Label A marks the video, label B the playback controls below it, label C a clock in the top right corner reading 6pm, and label D a text box under the video, next to a picture of the Stretch robot, that reads: Since you're watching Netflix, I brought your charger so your battery doesn't run out.}]{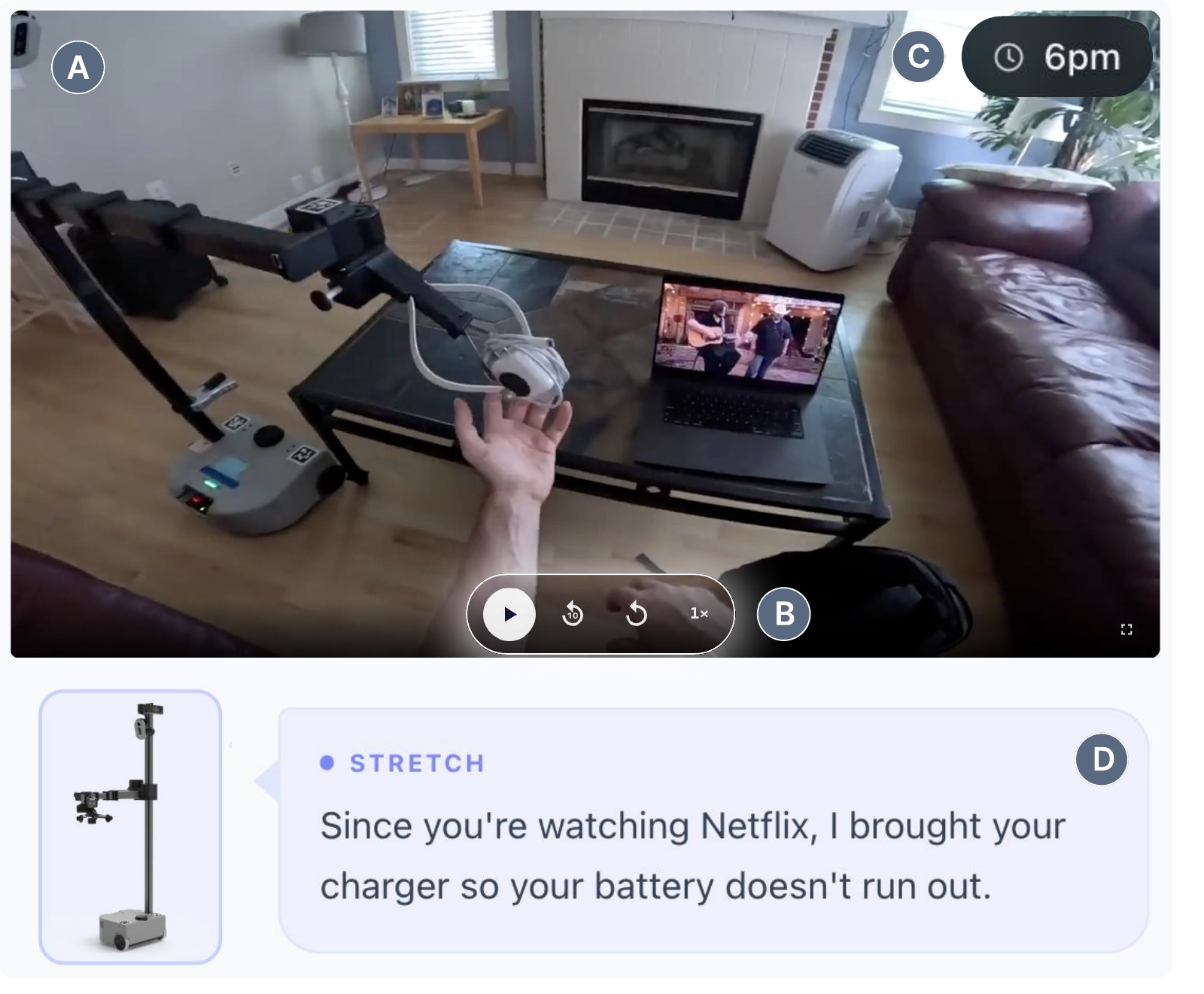}
  \Description{Annotated screenshot of the study interface. A first-person video frame shows the robot arm handing a laptop charger to a person seated on a couch in front of a laptop playing a video. Label A marks the video, label B the playback controls below it, label C a clock in the top right corner reading 6pm, and label D a text box under the video, next to a picture of the Stretch robot, that reads: Since you're watching Netflix, I brought your charger so your battery doesn't run out.}
  \caption{\small{
        (A) Sample video frame from the user study with (B) playback controls, (C) time of the day context and (D) robot explanation, for the \texttt{return-\allowbreak{}netflix-\allowbreak{}charger} scenario (row 4,  \cref{tab:short-list-scenarios-explanations}).
    }}
  \label{fig:sample_video_frame}
\end{figure}

\begin{figure}[b]
  \centering
\vspace{-1mm}  \includegraphics[width=.99\linewidth,
  alt={Flowchart of the study procedure with eight steps in sequence: study introduction, attention check, robot introduction, scenario video, comprehension questionnaire, robot explanation (condition-dependent, drawn with a dashed outline), trust questionnaire, and competence questionnaire. An arrow labeled 10 times loops from the trust questionnaire back to the scenario video.}]{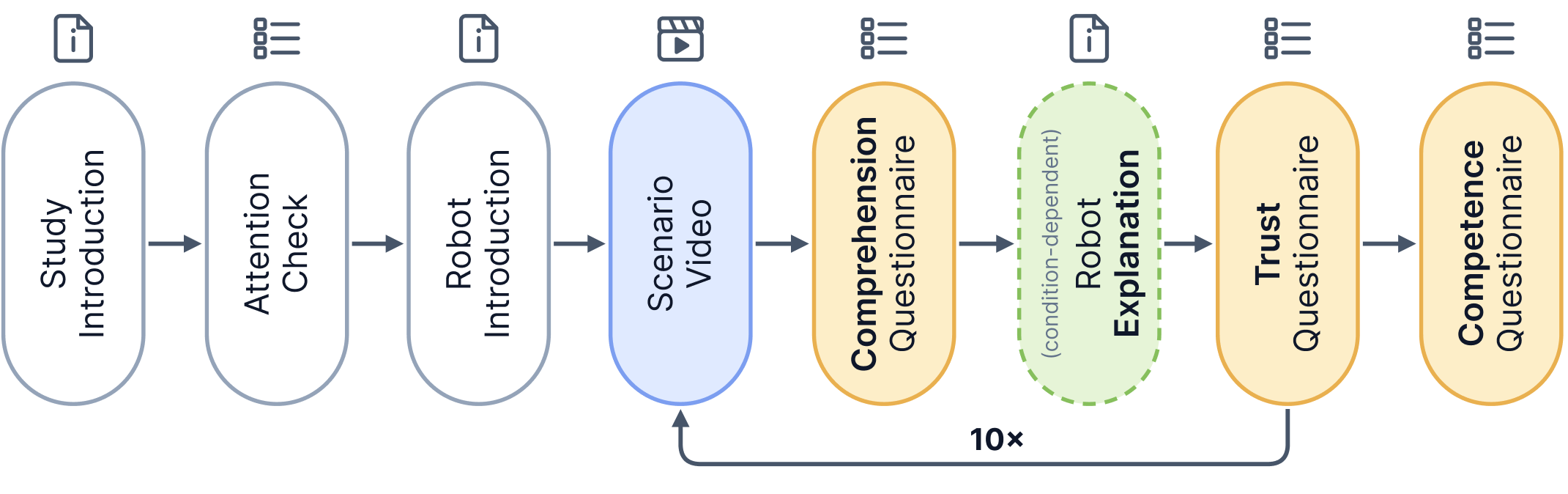}
\Description{Flowchart of the study procedure with eight steps in sequence: study introduction, attention check, robot introduction, scenario video, comprehension questionnaire, robot explanation (condition-dependent, drawn with a dashed outline), trust questionnaire, and competence questionnaire. An arrow labeled 10 times loops from the trust questionnaire back to the scenario video.}
  \vspace{-2mm}
  \caption{\small{Overview of user study procedure.}}
  \label{fig:study_procedure}
  \vspace{-3mm}
\end{figure}

\smallskip
\noindent
\textit{\textbf{Study Introduction}}: We introduced participants to ``Alex'', a resident whose daily activities they would observe through a series of videos, and asked them to candidly report their impressions as they watched. Participants first watched a three-minute video of Alex's morning routine without the robot (nine minutes of footage shown at 3$\times$ speed) to familiarize themselves with the environment and establish a baseline for an attention check. To guarantee complete viewing, we disabled the video scrubber and fast-forward controls; participants could only play, pause, replay, rewind by 10 seconds, or slow down the playback~(\cref{fig:sample_video_frame}B).

\smallskip
\noindent \textit{\textbf{Attention Check}}: We evaluated participant attention using four multiple-choice questions about the introductory video (e.g., \textit{``what color was the couch?''}), and excluded those who scored below 50\%.

\smallskip
\noindent \textit{\textbf{Robot Introduction}}: We introduced Stretch by showing two animated images and describing it as a mobile home assistant that observes its surroundings via camera and manipulates objects with a \textit{``stretchy''} arm. We explained that Stretch learns a resident's routines over time to improve its assistance and had already been living with Alex for one month.

\smallskip
\noindent \textit{\textbf{Scenario Videos}}: Participants viewed 10 of 19 possible scenarios, 30 sec long on average, in a randomized order fully counterbalanced across conditions. To provide context, each video begins with Alex performing an everyday activity (e.g., reading, eating, watching TV) alongside a visible clock indicating the time of day~(\cref{fig:sample_video_frame}(C)). The clip then concludes with Stretch executing an assistive action, such as bringing a banana or turning off the lights. 

\smallskip
\noindent \textit{\textbf{Comprehension Questionnaire}}: Immediately after each video, we assessed participants' understanding of the robot's behavior using two questions. First, we asked for a freeform text response to \textit{``Why do you think Stretch did this?''} to gauge whether they understood the underlying robot reasoning. Second, we measured their confidence using a continuous 5-point scale responding to \textit{``How confident are you in the above answer?''}.
We administered this questionnaire \textit{before} presenting the explanation for that scenario, to avoid making the assessment trivial.

\smallskip
\noindent \textit{\textbf{Robot Explanation (condition-dependent)}}: For conditions that involve explanations, we presented the corresponding explanation for Stretch's action on a new screen after the previous questionnaire is completed. Examples are shown in Table \ref{tab:short-list-scenarios-explanations} and \appendixref{app:explanations}.
The website did not allow participants to go back and modify answers to the Comprehension Questionnaire after seeing the explanation.

\smallskip
\noindent \textit{\textbf{Trust Questionnaire}}: Following the explanation (when applicable), participants rated the statement \textit{``I trust that Stretch did the right thing in this situation''} on a continuous 1--5 scale.  

\smallskip
\noindent \textit{\textbf{Competence Questionnaire}}: After viewing all 10 scenarios, participants evaluated the robot's overall capabilities using the RoSAS competence subscale~\cite{carpinella2017robotic}.

\begin{table}[t]
  \centering
  \small
  \setlength{\tabcolsep}{4pt}
  \caption{\small{
      Example LLM comprehension scores for participant responses to the \texttt{kitchen-ipad} scenario (row 2, ~\cref{tab:short-list-scenarios-explanations}). Scores of 4--5 count as correct comprehension.
  }}
  \vspace{-0.5mm}
  \label{tab:llm-scores-examples}
    \footnotesize
  \begin{tabular}{@{}>{\raggedright\arraybackslash}p{0.44\linewidth}clc@{}}
    \toprule
    Sample response & Score & Rubric & Correct \\
    \midrule
    \textit{``To clean up the table''} & 1 & Wrong & No \\
    \textit{``Programmed task''} & 2 & Generic & No \\
    \textit{``Maybe to put it away''} & 3 & Weak & No \\
    \arrayrulecolor{black!20}\midrule[0.3pt]\arrayrulecolor{black}
    \rowcolor{green!8}
    \textit{``To get Alex packed for work''} & 4 & Approximate & \textbf{Yes} \\
    \rowcolor{green!8}
    \textit{``Maybe to take it to a charger?''} & 5 & Full & \textbf{Yes} \\
    \midrule
    \multicolumn{4}{@{}>{\raggedright\arraybackslash}p{\linewidth}@{}}{\textbf{Actual robot explanation:} \textit{Since you have a class later today, I've plugged in your iPad so it's charged and ready for your notes before you head out.}} \\
    \bottomrule
  \end{tabular}
\end{table}

\vspace{-6pt}
\subsection{Participants}

We recruited a total of 262 participants across the three experiments, through the online platform Prolific. Participation was limited to residents of the USA with English as their primary language, and compensated at a rate of \$15/hour (\$5 for the 20-minute study). After excluding 5 participants whose attention scores were below 50\%, our final sample consisted of 257 participants across six experiment conditions aged 19--84 ($M = 42.3$, $SD = 13.5$; 132 male, 125 female), 41-45 users per condition.
Each participant took part in exactly one of six conditions (\cref{tab:conditions}).
The experiments were conducted sequentially between July and September 2026, with participants being assigned to conditions in a round-robin sequence in order of arrival within each experiment.
A Kruskal-Wallis test for age and $\chi^2$ test for sex confirmed there were no significant demographic differences across the experimental conditions (all $p > .05$).
All procedures were approved by the university IRB.

\vspace{-6pt}
\subsection{Metrics}
\label{subsec:metrics}

We use the following metrics to analyze user responses to our study:

\textbf{Perceived Competence}: We calculated Perceived Competence metric by averaging the six adjectives comprising the RoSAS competence subscale (Capable, Competent, Responsive, Interactive, Reliable, Knowledgeable)~\cite{carpinella2017robotic}. Participants rated each trait on a continuous 1--5 scale, which resulted in a composite score with excellent internal consistency across all conditions (Cronbach's $\alpha \ge .95$).

\textbf{Situational Trust}: We computed a single user-level trust score by averaging each participant's 10 per-scenario ratings. These ratings demonstrated high internal consistency within users across all scenarios (Cronbach's $\alpha \ge .88$). 
Rated after each action and its explanation, this item captures \emph{situational} trust rather than the broader construct of multidimensional HRI trust scales~\cite{campagna2025systematic}.

\textbf{Comprehension Rate}:
We measured Comprehension Rate, using freeform text responses in the Comprehension Questionnaire.
We collected the responses \textit{before} providing the explanation of the same scenario (\cref{fig:study_procedure}), to measure how well explanations of earlier actions helped participants infer the reasoning behind subsequent, novel actions. 
We used an automated LLM-as-judge pipeline (\texttt{Gemini 2.5 Flash}) to determine whether or not the participant's comprehension was correct for each scenario, and measured comprehension rate as the proportion of correctly understood scenarios. 

To assess comprehension of each scenario, we used an LLM to predict a comprehension score on a 5-point integer scale, by prompting it with the ground truth explanation, the participant's freeform text response, and a scoring rubric (full prompt in \appendixref{app:prompt}). 
~\cref{tab:llm-scores-examples} shows example scores for the \texttt{kitchen-ipad} scenario, in which the robot takes a tablet from the table to a charger. Responses scored 1--3, such as ``maybe in an effort to clean up'' were treated as failed comprehension, and responses scored 4--5 that correctly identified the action's objective, such as ``maybe to take it to a charger?'', were rated correct. We consider both approximate and full matches as correct comprehension because we cannot expect online participants to have access to the full context, e.g., the fact that the resident has a class later that day.
To validate the LLM scores against human judgment, an independent rater, blind to the LLM scores, rated 60 condition-stratified responses using the same rubric. Human and LLM ratings agreed on correct versus incorrect comprehension for 81.7\% of responses (Cohen's $\kappa = .64$, substantial agreement), and the quadratic-weighted $\kappa$ on the full 1--5 rubric score was $.76$.
Comprehension rate was the fraction of scenarios that each user correctly comprehended.

\vspace{0.5em}
All subjective self-reported items utilized a 1–5 continuous rating scale (1 = Strongly Disagree, 5 = Strongly Agree), captured via a continuous UI slider.
We employed pairwise Welch's t-tests, which account for unequal variances\,\footnote{Although some distributions showed the left skew typical of ceiling effects, all significance decisions were confirmed by Mann-Whitney U tests.} to analyze these metrics. To account for multiple comparisons across our primary hypotheses, we applied the Holm-Bonferroni adjustment to the $p$-values.

\vspace{-6pt}

\section{Results}
\label{sec:results}

We present the results of our study in three experiments, first establishing the benefits of informative explanations for proactive robot actions, then examining the effects of allowing users to initiate explanation requests, and finally exploring robot-initiated strategies.

\vspace{-6pt}

\subsection{Exp. I: Informativeness of Explanations}
\label{subsection:experiment2}

\begin{figure}[t]
  \centering
  \includegraphics[width=\linewidth,
    alt={Three-panel chart for Experiment I comparing Control (CON, n=41), Generic Explanation (GEN, n=43) and Informative Explanation (INF, n=43). Panel A, perceived competence on a 1 to 5 scale, box plots with individual points: means 3.89, 3.71 and 4.32; Informative is higher than Control (p=.009) and Generic (p=.002). Panel B, situational trust on a 1 to 5 scale: means 3.85, 3.71 and 4.25; Informative is higher than Control (p=.005) and Generic (p=.001). Panel C, comprehension rate, bar chart with error bars: 49.8 percent, 41.9 percent and 68.8 percent; Informative is higher than Control and Generic (both p<.001). Welch t-tests, two-sided, Holm-Bonferroni adjusted within panel.}]{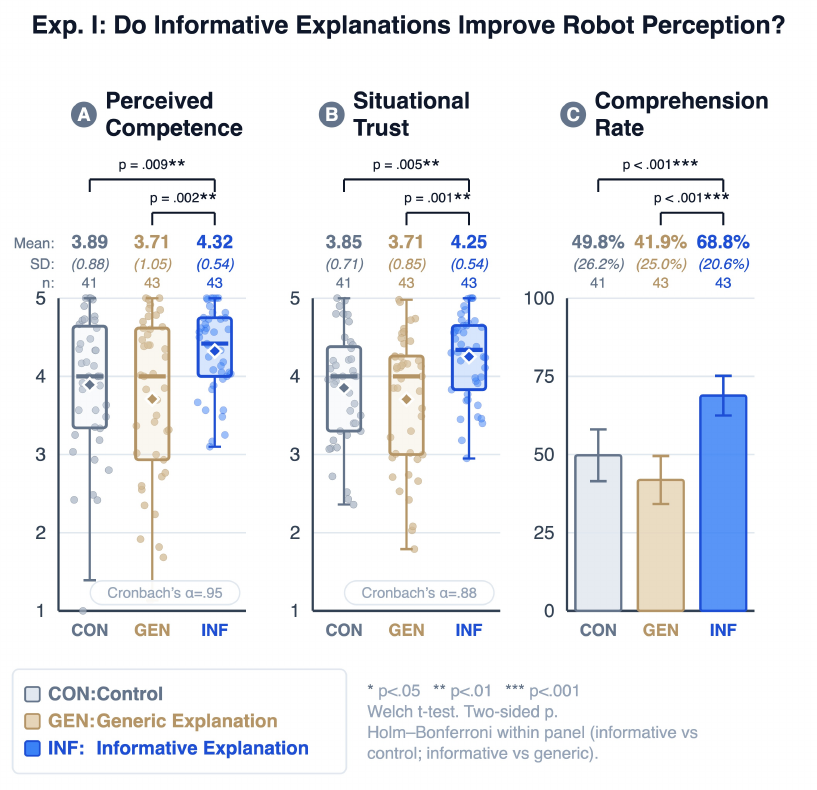}
  \Description{Three-panel chart for Experiment I comparing Control (CON, n=41), Generic Explanation (GEN, n=43) and Informative Explanation (INF, n=43). Panel A, perceived competence on a 1 to 5 scale, box plots with individual points: means 3.89, 3.71 and 4.32; Informative is higher than Control (p=.009) and Generic (p=.002). Panel B, situational trust on a 1 to 5 scale: means 3.85, 3.71 and 4.25; Informative is higher than Control (p=.005) and Generic (p=.001). Panel C, comprehension rate, bar chart with error bars: 49.8 percent, 41.9 percent and 68.8 percent; Informative is higher than Control and Generic (both p<.001). Welch t-tests, two-sided, Holm-Bonferroni adjusted within panel.}
\vspace{-4mm}
  \caption{
    \small{Effect of \treatInfShort explanations compared against no explanations (\controlShort) and providing generic explanations (\treatGenericShort) scenarios. \treatInfShort condition shows significantly better Perceived Competence, Situational Trust, and Comprehension Rate than the other two conditions.}
    }
  \label{fig:results-keystats-informative}
\end{figure}

Our first experiment examined the benefits of informative explanations for proactive robot actions. We compared the informative explanations defined in Section~\ref{sec:explanations} against a no-explanation control condition. Following prior work~\cite{walker2020human}, we additionally included a generic explanation condition, in which the robot provided a generic justification for its action (e.g., ``because it would be useful’’) without explaining the reasoning behind it. We evaluated these conditions in terms of user comprehension, trust, and perceived robot competence, as detailed below.

\vspace{1em}
\noindent \textit{Conditions}. We used the procedure described in ~\cref{subsection:procedure} to conduct a between-subject comparison of three conditions:

\smallskip

\noindent\hangindent=1.5em
\textbf{\controlAbr}: \textbf{\control}: The robot provided no explanations.

\noindent\hangindent=1.5em
\textbf{\treatGenericAbr}: \textbf{\treatGeneric}: After showing each clip and administering the comprehension-related questions, the robot provided a generic explanation with minimal information about the robot's reasoning , e.g. \textit{``Threw away the milk because I thought it would be helpful to you.''} To create a generic explanation, we created a templated explanation with the robot action and a generic phrase, such as `I thought it would be helpful', and paraphrased it using an LLM to maintain the same level of naturalness as our other explanations.

\noindent\hangindent=1.5em
\textbf{\treatInfAbr}: \textbf{\treatInf}: Same condition as above, except the robot provided an Informative Explanation described in ~\cref{sec:explanations}, e.g. \textit{``The milk was expired, so I've gone ahead and thrown it away for you.''}

\smallskip
\noindent We investigate \textbf{RQ1} through the following research hypotheses:

\textbf{H1-A}: Informative explanations of robot actions will increase users' \textbf{perceived competence} of the robot, relative to both no explanation and generic explanations.

\textbf{H1-B}: Informative explanations of robot actions will increase \textbf{situational trust} in the robot, relative to both no explanation and generic explanations.

\textbf{H1-C}: Informative explanations of robot actions will increase users' \textbf{comprehension rate} of those actions, relative to both no explanation and generic explanations.

\vspace{1em}
\noindent \textit{Results}. 
The results are summarized in \cref{fig:results-keystats-informative}.
Perceived robot Competence was statistically significantly higher in the \treatInfShort condition, compared to both \controlShort and \treatGenericShort conditions, \textbf{supporting H1-A}. 
 Situational trust also showed significantly higher scores in the \treatInfShort condition than in the other two conditions, \textbf{supporting H1-B}.
Comprehension Rate, measured as how well the users understood why the robot did what it did \textit{before even seeing the explanation}, was also significantly higher for users in the \treatInfShort condition, \textbf{supporting H1-C}. 
Overall, our findings suggest that users benefit most when the robot explains its actions in an informed manner by providing explicit reasoning. 
Moreover, our data suggests that providing informative explanations throughout the study improves user comprehension of robot actions over time (additional results on temporal trends in \appendixref{app:results_temporal}), despite each subsequent scenario being entirely novel.

Prior work on explanations when robot intent is not fully known to the user~\cite{walker2020human} found that explanations that simply state ``because [it] thought it would be useful to know'' improve user perceptions of robot competence. 
Our results, in contrast, do not show any benefit of uninformative explanations. 
In~\cite{walker2020human}, the robot was given a task of inventorying boxes and the proactivity was exhibited through curiosity-based actions that diverge from the task, where even a minimal acknowledgment of intent provides the user with some information which they otherwise lack. In our domain, in contrast, the action itself seems reasonable, raising the apparent competence and trust of the control condition, beyond which uninformative explanations do not help. This is further supported by some of the users' free-form comments in the \treatGenericShort condition, such as \textit{``[the robot is] still not fully explaining why those specific items were chosen at that particular time. Including that [information] would make for better reasoning and justification.''}.

\vspace{-6pt}

\subsection{Exp. II: User-Requested Explanations}
\label{subsection:experiment2}

As a robot performs many actions throughout the day, explaining every single one may be unnecessary and potentially annoying~\cite{Doncieux2022HumancenteredAA}. 
Prior works propose explanations as a response to explicit user questions~\cite{hannibal2023towards}, positing that whenever the user does not fully understand why the robot did something, they would ask a question. Thus, we study whether explaining only when asked will show benefits over no explanations across user comprehension as well as user perception of the robot compared to control, in the same way as explaining every action did in the previous experiment. 

\vspace{1em}
\noindent \textit{Conditions}. We used the procedure described in ~\cref{subsection:procedure} to conduct a between-subject comparison. We used \control from Experiment I as baseline and introduced one additional condition:

\smallskip

\noindent\hangindent=1.5em
\textbf{\treatNeedAbr}: \textbf{\treatNeed}: After showing each clip and asking the comprehension-related questions, we gave participants the option to explicitly request an explanation by typing ``need explanation''\footnote{Typing the request simulates the effort of making a verbal request to the robot.}. Only upon this request did the robot provide an informative explanation. 

\begin{figure}[t]
  \centering
  \includegraphics[width=\linewidth,
    alt={Three-panel chart for Experiment II comparing Control (CON, n=41) and Need-Based Explanation (NEED, n=43). Panel A, perceived competence on a 1 to 5 scale, box plots with individual points: means 3.89 and 4.21, not significant (p=.078). Panel B, situational trust on a 1 to 5 scale: means 3.85 and 4.18, significant (p=.026). Panel C, comprehension rate, bar chart with error bars: 49.8 percent and 54.0 percent, not significant (p=.473). Welch t-tests, two-sided.}]{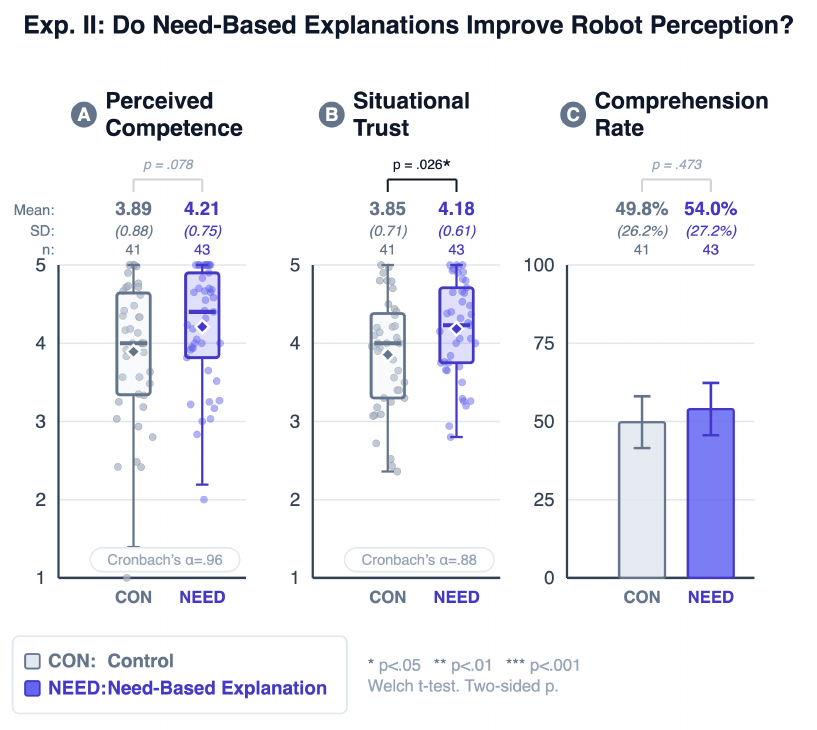}
  \Description{Three-panel chart for Experiment II comparing Control (CON, n=41) and Need-Based Explanation (NEED, n=43). Panel A, perceived competence on a 1 to 5 scale, box plots with individual points: means 3.89 and 4.21, not significant (p=.078). Panel B, situational trust on a 1 to 5 scale: means 3.85 and 4.18, significant (p=.026). Panel C, comprehension rate, bar chart with error bars: 49.8 percent and 54.0 percent, not significant (p=.473). Welch t-tests, two-sided.}
\vspace{-4mm}
  \caption{\small{Effect of \treatNeedShort explanations where users request explanations, compared against no explanations (\controlShort). \treatNeedShort condition shows significantly better Situational Trust, but does not improve Comprehension Rate over \controlShort.}}
  \label{fig:results-keystats-needbased}
\end{figure}

\vspace{1em}
\noindent We investigate \textbf{RQ2} through the following research hypotheses:

\textbf{H2-A}: Explaining only when asked will increase users' \textbf{perceived competence} of the robot relative to no explanation.

\textbf{H2-B}: Explaining only when asked will increase \textbf{situational trust} in the robot relative to no explanation.

\textbf{H2-C}: Explaining only when asked will increase users' \textbf{comprehension rate} of robot actions relative to no explanation.

\vspace{1em}
\noindent \textit{Results}. 
The results are summarized in~\cref{fig:results-keystats-needbased}. 
Participants in the \treatNeedShort condition reported significantly higher perceived trust than \controlShort, \textbf{supporting H2-B}. Although \treatNeedShort showed a higher mean perceived competence compared to \controlShort, we \textbf{did not observe sufficient statistical evidence to support H2-A} . 
Comprehension, however, did not differ significantly from \controlShort, \textbf{providing insufficient evidence in support of H2-C}.

This result reveals a distinction between participants' subjective perception of the robot and their objective understanding of it. Allowing users to request explanations preserved the positive effects on competence and trust, but explaining only the actions users selected did not improve overall comprehension. We had hypothesized H2-C based on the premise that users would request explanations for the actions they understood least, thereby gaining the most comprehension from the fewest explanations. The results, however, do not support our hypothesis. We therefore examined what drives explanation requests.

We modeled explanation requests using participants' objective comprehension and their self-reported confidence in comprehension. A logistic regression with user fixed effects showed that confidence strongly predicted requests:
each 1-point increase in confidence significantly reduces the user's odds of requesting an explanation ($Odds Ratio = 0.16$, $p < .001$). Conversely, the objective Comprehension Rate is only a weak independent predictor ($Odds Ratio = 0.78$, $p = .026$) and loses all statistical significance when confidence is included in the model. Moreover, confidence was only weakly correlated with actual comprehension ($r=.151$). Thus, \textbf{users do not reliably request explanations for the actions they understand least}.

Overall, \textcolor{needbasedPurple}{Need-Based Explanations} improve perceptions of the robot but not comprehension, likely because explanation requests are driven by users' confidence rather than their actual understanding. We next investigate whether the robot can more effectively select which actions to explain.

\vspace{-6pt}

\subsection{Exp. III: Robot-Initiated Explanations}
\label{subsection:experiment3}

Experiment II showed that user-requested explanations  did not significantly improve comprehension, and that users' requests tracked their confidence rather than their comprehension.
We therefore developed two robot-initiated strategies for deciding when to explain, while keeping the explanation content and average explanation rate the same as in the \treatNeedShort condition. Front-loaded explanations explain the robot’s first few actions, while ambiguous-only explanations target actions for which prior users showed lower comprehension. We hypothesized that both strategies would improve comprehension relative to the control while preserving the positive effects of explanations on perceived competence and trust.

\vspace{1em}
\textit{Conditions}. We used the procedure described in ~\cref{subsection:procedure} to conduct a between-subject comparison. We used \control (\controlAbr) from Experiment I as a baseline, and created two new conditions:

\smallskip

\noindent\hangindent=1.5em
\textbf{\treatFrontAbr}: \textbf{\treatFront}: The robot explained only the first five scenarios, providing an informative explanation. For the remaining five scenarios, the robot provided no explanation, mirroring the \controlShort condition.

\noindent\hangindent=1.5em
\textbf{\treatAmbAbr}: \textbf{\treatAmb}: The robot selectively explained only the five most ambiguous scenarios in the user's set, using an informative explanation. For the remaining five less ambiguous scenarios, no explanation was provided.
To determine the ambiguity of each scenario, we ranked all 19 scenarios based on their average Comprehension Rate from the \control baseline.
The presentation sequence of more ambiguous and less ambiguous scenarios was fully randomized for each participant.

\vspace{1em}
\noindent We investigate \textbf{RQ3} through the following research hypotheses:

\textbf{H3-A}: Explaining only the initial few actions or only ambiguous actions will increase users' \textbf{perceived competence} of the robot relative to no explanation.

\textbf{H3-B}: Explaining only the initial actions or only ambiguous actions will increase \textbf{situational trust} relative to no explanation.

\textbf{H3-C}: Explaining only the initial actions or only ambiguous actions will increase \textbf{comprehension rate} relative to no explanation.

\begin{figure}[t]
  \centering
  \includegraphics[width=\linewidth,
    alt={Three-panel chart for Experiment III comparing Control (CON, n=41), Frontloaded Explanations (FRNT, n=42) and Explanations for Ambiguous Only (AMB, n=45). Panel A, perceived competence on a 1 to 5 scale, box plots with individual points: means 3.89, 4.35 and 4.25; Frontloaded differs from Control (p=.023), Ambiguous Only does not (p=.053). Panel B, situational trust on a 1 to 5 scale: means 3.85, 4.31 and 4.16; Frontloaded differs from Control (p=.005), Ambiguous Only does not (p=.052). Panel C, comprehension rate, bar chart with error bars: 49.8 percent, 61.9 percent and 60.4 percent; neither differs significantly from Control (both p=.083). Welch t-tests, two-sided, Holm-Bonferroni adjusted within panel.}]{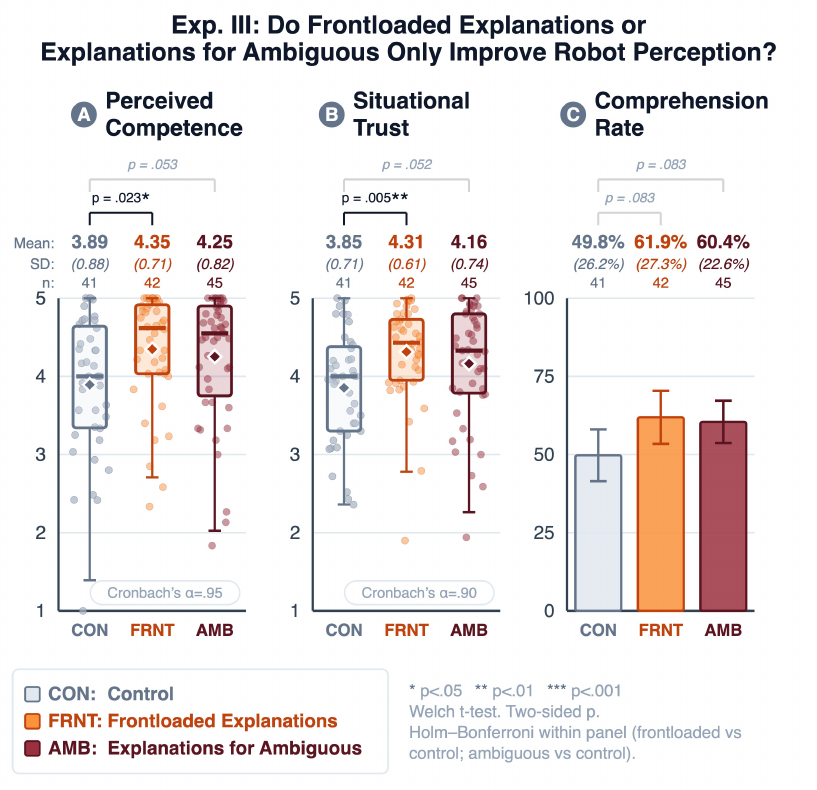}
  \Description{Three-panel chart for Experiment III comparing Control (CON, n=41), Frontloaded Explanations (FRNT, n=42) and Explanations for Ambiguous Only (AMB, n=45). Panel A, perceived competence on a 1 to 5 scale, box plots with individual points: means 3.89, 4.35 and 4.25; Frontloaded differs from Control (p=.023), Ambiguous Only does not (p=.053). Panel B, situational trust on a 1 to 5 scale: means 3.85, 4.31 and 4.16; Frontloaded differs from Control (p=.005), Ambiguous Only does not (p=.052). Panel C, comprehension rate, bar chart with error bars: 49.8 percent, 61.9 percent and 60.4 percent; neither differs significantly from Control (both p=.083). Welch t-tests, two-sided, Holm-Bonferroni adjusted within panel.}
  \caption{\small{Effect of robot-initiated explanation strategies against control across all three metrics. \treatFrontShort shows significantly better subjective perceptions, but neither \treatFrontShort nor \treatAmbShort shows significantly higher mean Comprehension Rate.}}
  \label{fig:results-keystats-frontloaded}
  \vspace{-.2cm}
\end{figure}

\vspace{1em}
\textit{Results}. 
We found that the two robot-initiated strategies differed in their effects on perceived competence and trust in the robot's actions (~\cref{fig:results-keystats-frontloaded}). \treatFront significantly improved perceived competence ($p=.023$) and trust ($p=.005$) relative to \controlShort, whereas \treatAmb had higher means on both measures but did not differ significantly from \controlShort (competence $p=.053$, trust $p=.052$), \textbf{partially supporting H3-A and H3-B}. One possible explanation for \treatFrontShort showing a significant effect where \treatAmbShort did not is that it follows an intuitive pattern—the robot explains initially and then stops—whereas explanations for the \treatAmbShort condition are driven by a criterion opaque to the users. In contrast, explanations in \treatNeedShort occurred when users expected them and gave users control over when explanations were provided. We observed a higher mean comprehension rate for both robot-initiated strategies, \treatFrontShort and \treatAmbShort, compared to \controlShort, but we \textbf{did not observe sufficient statistical evidence to support H3-C} ($p=0.083$ for both). We also conducted a direct comparison between the three strategies that use a limited budget, \treatNeedAbr, \treatFrontAbr, and \treatAmbAbr, and found no statistically significant pairwise difference (all $p>=0.18$, see \appendixref{app:limited_budget} for full results). The comparison is inconclusive, so we make no claims about their relative effectiveness.

Together, our findings show that robot-initiated explanations can retain subjective benefits under a limited explanation budget, significantly so for \treatFrontShort, but our simple strategies did not significantly improve comprehension. Here again, the subjective and objective measures dissociated. 

\section{Discussion}

Three core findings emerge from our experiments, together yielding design guidelines for proactive robot explanations.

\textit{Informativeness is necessary}. Only explanations that conveyed the robot's reasoning improved how users perceived and understood it. Prior HRI work found that even generic statements of intent improved perceived competence for a robot performing off-task actions~\cite{walker2020human}. We find no such benefit. When a proactive action is itself reasonable, acknowledging intent is not enough — only explanations that convey the robot's reasoning improve how users perceive and understand it.

\textit{Subjective and objective benefits dissociate}. Under a limited explanation budget, strategies that improved how users perceived the robot did not significantly improve how well they understood it. Perceived competence and trust appear to track the regularity of the robot's explanation behavior as well as its informativeness: they improved under patterns users could recognize (every action, on request, or the first few) but not significantly under a criterion users could not observe. We did not manipulate regularity directly, so we offer this as an interpretation, not a tested mechanism. Comprehension instead tracked reasoning content. The Generic condition isolates this, keeping the form and frequency of explanations but removing the reasoning, and comprehension was significantly lower than with informative explanations.

\textit{Users do not ask for explanations where they need them}. Requests were driven by confidence rather than comprehension, and confidence correlated only weakly with actual understanding. Letting users decide therefore allocates explanations according to a signal only weakly related to need.

Overall, our findings result in a \textit{goal-dependent design guideline} for explanations in proactive robots. If the aim is to improve how users perceive the robot, a limited budget delivered in a predictable pattern (on request or upfront) is sufficient. If the aim is to improve how well they understand it, our data supports the effectiveness of explaining every action, and indicates that user requests alone should not be relied on to decide when explanations are needed.

\vspace{.5em}

\textbf{Limitations and Future Work}: Our scenarios featured widely relatable tasks, but broad recruitment required a video-based rather than in-person study. The use of video abstracted away the physical presence, timing, and intrusiveness of a mobile manipulator, limiting our ability to measure intrusiveness or frustration from over-explaining. We also studied only appropriate robot actions, leaving proactive errors, which are likely in practice, for future work. Finally, we focused on initial interactions, when users are forming an understanding of the robot; longitudinal studies are needed to determine how explanations should adapt or fade when novel proactive actions are repeated over longer time horizons.

\begin{acks}
This work was supported in part by NSF IIS-2112633.
\end{acks}

\printbibliography

@article{chakraborti2020emerging,
  title={The emerging landscape of explainable ai planning and decision making},
  author={Chakraborti, Tathagata and Sreedharan, Sarath and Kambhampati, Subbarao},
  journal={arXiv preprint arXiv:2002.11697},
  year={2020}
}

@inproceedings{grosinger2016making,
  title={Making Robots Proactive through Equilibrium Maintenance.},
  author={Grosinger, Jasmin and Pecora, Federico and Saffiotti, Alessandro},
  booktitle={IJCAI},
  volume={16},
  pages={3375--3381},
  year={2016}
}

@article{du2020ave,
  title={Ave: Assistance via empowerment},
  author={Du, Yuqing and Tiomkin, Stas and Kiciman, Emre and Polani, Daniel and Abbeel, Pieter and Dragan, Anca},
  journal={Advances in Neural Information Processing Systems},
  volume={33},
  pages={4560--4571},
  year={2020}
}

@InProceedings{patel2022proactive,
  title = 	 {Proactive Robot Assistance via Spatio-Temporal Object Modeling},
  author =       {Patel, Maithili and Chernova, Sonia},
  booktitle = 	 {Proceedings of The 6th Conference on Robot Learning},
  pages = 	 {881--891},
  year = 	 {2023},
  editor = 	 {Liu, Karen and Kulic, Dana and Ichnowski, Jeff},
  volume = 	 {205},
  series = 	 {Proceedings of Machine Learning Research},
  month = 	 {14--18 Dec},
  publisher =    {PMLR},
  url = 	 {https://proceedings.mlr.press/v205/patel23a.html},
}

@InProceedings{patel2023predicting,
  title = 	 {Predicting Routine Object Usage for Proactive Robot Assistance},
  author =       {Patel, Maithili and Prakash, Aswin Gururaj and Chernova, Sonia},
  booktitle = 	 {Proceedings of The 7th Conference on Robot Learning},
  pages = 	 {1068--1083},
  year = 	 {2023},
  editor = 	 {Tan, Jie and Toussaint, Marc and Darvish, Kourosh},
  volume = 	 {229},
  series = 	 {Proceedings of Machine Learning Research},
  month = 	 {06--09 Nov},
  publisher =    {PMLR},
  url = 	 {https://proceedings.mlr.press/v229/patel23a.html},
}

@inproceedings{kostavelis2018ramcip,
  title={RAMCIP robot: A personal robotic assistant; demonstration of a complete framework},
  author={Kostavelis, Ioannis and Giakoumis, Dimitrios and Peleka, Georgia and Kargakos, Andreas and Skartados, Evangelos and Vasileiadis, Manolis and Tzovaras, Dimitrios},
  booktitle={Proceedings of the European conference on computer vision (ECCV) workshops},
  year={2018}
}

@article{dhakal2024anticipatory,
  title={Anticipatory Task and Motion Planning},
  author={Dhakal, Roshan and Nguyen, Duc M and Silver, Tom and Xiao, Xuesu and Stein, Gregory J},
  journal={arXiv preprint arXiv:2407.13694},
  year={2024}
}

@inproceedings{huang2016anticipatory,
  title={Anticipatory robot control for efficient human-robot collaboration},
  author={Huang, Chien-Ming and Mutlu, Bilge},
  booktitle={2016 11th ACM/IEEE international conference on human-robot interaction (HRI)},
  pages={83--90},
  year={2016},
  organization={IEEE}
}

@inproceedings{nemlekar2023transfer,
  title={Transfer Learning of Human Preferences for Proactive Robot Assistance in Assembly Tasks},
  author={Nemlekar, Heramb and Dhanaraj, Neel and Guan, Angelos and Gupta, Satyandra K and Nikolaidis, Stefanos},
  booktitle={Proceedings of the 2023 ACM/IEEE International Conference on Human-Robot Interaction},
  pages={575--583},
  year={2023},
}

@article{ramachandruni2023uhtp,
  title={UHTP: A User-Aware Hierarchical Task Planning Framework for Communication-Free, Mutually-Adaptive Human-Robot Collaboration},
  author={Ramachandruni, Kartik and Kent, Cassandra and Chernova, Sonia},
  journal={ACM Transactions on Human-Robot Interaction},
  year={2023},
  publisher={ACM New York, NY}
}

@inproceedings{puig2023nopa,
  title={Nopa: Neurally-guided online probabilistic assistance for building socially intelligent home assistants},
  author={Puig, Xavier and Shu, Tianmin and Tenenbaum, Joshua B and Torralba, Antonio},
  booktitle={2023 IEEE International Conference on Robotics and Automation (ICRA)},
  pages={7628--7634},
  year={2023},
  organization={IEEE}
}

@article{puig2020watch,
  title={Watch-and-help: A challenge for social perception and human-ai collaboration},
  author={Puig, Xavier and Shu, Tianmin and Li, Shuang and Wang, Zilin and Liao, Yuan-Hong and Tenenbaum, Joshua B and Fidler, Sanja and Torralba, Antonio},
  journal={arXiv preprint arXiv:2010.09890},
  year={2020}
}

@inproceedings{hayes2015effective,
  title={Effective robot teammate behaviors for supporting sequential manipulation tasks},
  author={Hayes, Bradley and Scassellati, Brian},
  booktitle={2015 IEEE/RSJ International Conference on Intelligent Robots and Systems (IROS)},
  pages={6374--6380},
  year={2015},
  organization={IEEE}
}

@article{saunders2015teach,
  title={“teach me--show me”—end-user personalization of a smart home and companion robot},
  author={Saunders, Joe and Syrdal, Dag Sverre and Koay, Kheng Lee and Burke, Nathan and Dautenhahn, Kerstin},
  journal={IEEE Transactions on Human-Machine Systems},
  volume={46},
  number={1},
  pages={27--40},
  year={2015},
  publisher={IEEE},
  url={https://ieeexplore.ieee.org/stamp/stamp.jsp?arnumber=7322264}
}

@inproceedings{wachowiak_when_2024,
author = {Wachowiak, Lennart and Fenn, Andrew and Kamran, Haris and Coles, Andrew and Celiktutan, Oya and Canal, Gerard},
title = {When Do People Want an Explanation from a Robot?},
year = {2024},
isbn = {9798400703225},
publisher = {Association for Computing Machinery},
address = {New York, NY, USA},
booktitle = {Proceedings of the 2024 ACM/IEEE International Conference on Human-Robot Interaction},
pages = {752–761},
numpages = {10},
location = {Boulder, CO, USA},
series = {HRI '24}
}

@inproceedings{peng_design_2019,
	address = {Glasgow Scotland Uk},
	title = {Design and {Evaluation} of {Service} {Robot}'s {Proactivity} in {Decision}-{Making} {Support} {Process}},
	isbn = {978-1-4503-5970-2},
	language = {en},
	booktitle = {Proceedings of the 2019 {CHI} {Conference} on {Human} {Factors} in {Computing} {Systems}},
	publisher = {ACM},
	author = {Peng, Zhenhui and Kwon, Yunhwan and Lu, Jiaan and Wu, Ziming and Ma, Xiaojuan},
	month = may,
	year = {2019},
}

@article{baraglia_efficient_2017,
	title = {Efficient human-robot collaboration: {When} should a robot take initiative?},
	volume = {36},
	issn = {0278-3649},
	shorttitle = {Efficient human-robot collaboration},
	number = {5-7},
	journal = {The International Journal of Robotics Research},
	author = {Baraglia, Jimmy and Cakmak, Maya and Nagai, Yukie and Rao, Rajesh PN and Asada, Minoru},
	month = jun,
	year = {2017},
	note = {Publisher: SAGE Publications Ltd STM},
	pages = {563--579},
}

@inproceedings{gross_robot_2015,
	title = {Robot companion for domestic health assistance: {Implementation}, test and case study under everyday conditions in private apartments},
	shorttitle = {Robot companion for domestic health assistance},
	booktitle = {2015 {IEEE}/{RSJ} {International} {Conference} on {Intelligent} {Robots} and {Systems} ({IROS})},
	author = {Gross, Horst-Michael and Mueller, Steffen and Schroeter, Christof and Volkhardt, Michael and Scheidig, Andrea and Debes, Klaus and Richter, Katja and Doering, Nicola},
	month = sep,
	year = {2015},
}

@misc{singh_systematic_2025,
	title = {A {Systematic} {Review} of {Human}-{AI} {Co}-{Creativity}},
	publisher = {arXiv},
	author = {Singh, Saloni and Hindriks, Koen and Heylen, Dirk and Baraka, Kim},
	month = jun,
	year = {2025},
	note = {arXiv:2506.21333},
}

@inproceedings{walker2020human,
  title={Human perceptions of a curious robot that performs off-task actions},
  author={Walker, Nick and Weatherwax, Kevin and Allchin, Julian and Takayama, Leila and Cakmak, Maya},
  booktitle={Proceedings of the 2020 ACM/IEEE International Conference on Human-Robot Interaction},
  pages={529--538},
  year={2020}
}

@inproceedings{carpinella2017robotic,
  title={The robotic social attributes scale (RoSAS) development and validation},
  author={Carpinella, Colleen M and Wyman, Alisa B and Perez, Michael A and Stroessner, Steven J},
  booktitle={Proceedings of the 2017 ACM/IEEE International Conference on human-robot interaction},
  pages={254--262},
  year={2017}
}

@inproceedings{kemp2022design,
  title={The design of stretch: A compact, lightweight mobile manipulator for indoor human environments},
  author={Kemp, Charles C and Edsinger, Aaron and Clever, Henry M and Matulevich, Blaine},
  booktitle={2022 International Conference on Robotics and Automation (ICRA)},
  pages={3150--3157},
  year={2022},
  organization={IEEE}
}

@incollection{hannibal2023towards,
  title={Towards a questions-centered approach to explainable human-robot interaction},
  author={Hannibal, Glenda and Lindner, Felix},
  booktitle={Social Robots in Social Institutions},
  pages={406--415},
  year={2023},
  publisher={IOS Press}
}

@article{Doncieux2022HumancenteredAA,
  title={Human-centered AI and robotics},
  author={St{\'e}phane Doncieux and R. Chatila and Sirko Straube and Frank Kirchner},
  journal={AI Perspectives},
  year={2022},
  volume={4},
  url={https://api.semanticscholar.org/CorpusID:246363887}
}

@misc{das_semantic_2021,
	title = {Semantic-{Based} {Explainable} {AI}: {Leveraging} {Semantic} {Scene} {Graphs} and {Pairwise} {Ranking} to {Explain} {Robot} {Failures}},
	shorttitle = {Semantic-{Based} {Explainable} {AI}},
	publisher = {arXiv},
	author = {Das, Devleena and Chernova, Sonia},
	month = aug,
	year = {2021},
	note = {arXiv:2108.03554 [cs]},
}

@inproceedings{das_explainable_2021,
	address = {Boulder CO USA},
	title = {Explainable {AI} for {Robot} {Failures}: {Generating} {Explanations} that {Improve} {User} {Assistance} in {Fault} {Recovery}},
	isbn = {978-1-4503-8289-2},
	shorttitle = {Explainable {AI} for {Robot} {Failures}},
	language = {en},
	booktitle = {Proceedings of the 2021 {ACM}/{IEEE} {International} {Conference} on {Human}-{Robot} {Interaction}},
	publisher = {ACM},
	author = {Das, Devleena and Banerjee, Siddhartha and Chernova, Sonia},
	month = mar,
	year = {2021},
	pages = {351--360},
}

@inproceedings{khanna_effects_2023,
	title = {Effects of {Explanation} {Strategies} to {Resolve} {Failures} in {Human}-{Robot} {Collaboration}},
	issn = {1944-9437},
	booktitle = {2023 32nd {IEEE} {International} {Conference} on {Robot} and {Human} {Interactive} {Communication} ({RO}-{MAN})},
	author = {Khanna, Parag and Yadollahi, Elmira and Björkman, Mårten and Leite, Iolanda and Smith, Christian},
	month = aug,
	year = {2023},
	note = {ISSN: 1944-9437},
	pages = {1829--1836},
}

@inproceedings{tagliamonte_generalizable_2024,
	address = {New York, NY, USA},
	series = {{HRI} '24},
	title = {A {Generalizable} {Architecture} for {Explaining} {Robot} {Failures} {Using} {Behavior} {Trees} and {Large} {Language} {Models}},
	isbn = {979-8-4007-0323-2},
	booktitle = {Companion of the 2024 {ACM}/{IEEE} {International} {Conference} on {Human}-{Robot} {Interaction}},
	publisher = {Association for Computing Machinery},
	author = {Tagliamonte, Christian and Maccaline, Daniel and LeMasurier, Gregory and Yanco, Holly A.},
	month = mar,
	year = {2024},
	pages = {1038--1042},
}

@misc{gu_demonstration_2024,
	title = {Demonstration {Based} {Explainable} {AI} for {Learning} from {Demonstration} {Methods}},
	publisher = {arXiv},
	author = {Gu, Morris and Croft, Elizabeth and Kulic, Dana},
	month = oct,
	year = {2024},
	note = {arXiv:2410.05715 [cs.RO]},
}

@inproceedings{sagar_batcave_2025,
	title = {{BaTCAVe}: {Trustworthy} {Explanations} for {Robot} {Behaviors}},
	shorttitle = {{BaTCAVe}},
	booktitle = {2025 {IEEE}/{RSJ} {International} {Conference} on {Intelligent} {Robots} and {Systems} ({IROS})},
	author = {Sagar, Som and Taparia, Aditya and Mankodiya, Harsh and Bidare, Pranav and Zhou, Yifan and Senanayake, Ransalu},
	month = oct,
	year = {2025},
	note = {arXiv:2409.10733 [cs.RO]},
	pages = {13867--13874},
}

@article{lee_improving_2025,
	title = {Improving the {Transparency} of {Robot} {Policies} {Using} {Demonstrations} and {Reward} {Communication}},
	issn = {2573-9522},
	language = {en},
	journal = {ACM Transactions on Human-Robot Interaction},
	author = {Lee, Michael and Simmons, Reid and Admoni, Henny},
	month = jun,
	year = {2025},
	pages = {3743150},
}

@inproceedings{luebbers_autonomous_2023,
	title = {Autonomous {Justification} for {Enabling} {Explainable} {Decision} {Support} in {Human}-{Robot} {Teaming}},
	isbn = {978-0-9923747-9-2},
	language = {en},
	booktitle = {Robotics: {Science} and {Systems} {XIX}},
	publisher = {Robotics: Science and Systems Foundation},
	author = {Luebbers, Matthew and Tabrez, Aaquib and Ruvane, Kyler and Hayes, Bradley},
	month = jul,
	year = {2023},
}

@article{kenny_towards_2023,
	title = {TOWARDS INTERPRETABLE DEEP REINFORCEMENT LEARNING WITH HUMAN-FRIENDLY PROTOTYPES},
	language = {en},
	author = {Kenny, Eoin M and Tucker, Mycal and Shah, Julie A},
	year = {2023},
}

@misc{sobrin-hidalgo_explaining_2024,
	title = {Explaining {Autonomy}: {Enhancing} {Human}-{Robot} {Interaction} through {Explanation} {Generation} with {Large} {Language} {Models}},
	shorttitle = {Explaining {Autonomy}},
	url = {http://arxiv.org/abs/2402.04206},
	urldate = {2026-09-06},
	publisher = {arXiv},
	author = {Sobrín-Hidalgo, David and González-Santamarta, Miguel A. and Guerrero-Higueras, Ángel M. and Rodríguez-Lera, Francisco J. and Matellán-Olivera, Vicente},
	month = feb,
	year = {2024},
	note = {arXiv:2402.04206 [cs.RO]},
}

@inproceedings{wang_i_2024,
	title = {I {Can} {Tell} {What} {I} am {Doing}: {Toward} {Real}-{World} {Natural} {Language} {Grounding} of {Robot} {Experiences}},
	shorttitle = {I {Can} {Tell} {What} {I} am {Doing}},
	url = {https://openreview.net/forum?id=1RX29znHlR},
	language = {en},
	urldate = {2025-06-07},
	author = {Wang, Zihan and Liang, Brian and Dhat, Varad and Brumbaugh, Zander and Walker, Nick and Krishna, Ranjay and Cakmak, Maya},
	month = jan,
	year = {2024},
}

@INPROCEEDINGS{leMasurier_2024,
  author={LeMasurier, Gregory and Tagliamonte, Christian and Breen, Jacob and Maccaline, Daniel and Yanco, Holly A.},
  booktitle={2024 33rd IEEE International Conference on Robot and Human Interactive Communication (ROMAN)}, 
  title={Templated vs. Generative: Explaining Robot Failures}, 
  year={2024},
  volume={},
  number={},
  pages={1346-1353},
  doi={10.1109/RO-MAN60168.2024.10731331}}

@inproceedings{hayes2017improving,
  title = {Improving robot controller transparency through autonomous policy explanation},
  author = {Hayes, Bradley and Shah, Julie A},
  booktitle = {Proceedings of the 2017 ACM/IEEE international conference on human-robot interaction},
  pages = {303--312},
  year = {2017},
}

@article{campagna2025systematic,
  title={A systematic review of trust assessments in human--robot interaction},
  author={Campagna, Giulio and Rehm, Matthias},
  journal={ACM Transactions on Human-Robot Interaction},
  volume={14},
  number={2},
  pages={1--35},
  year={2025},
  publisher={ACM, New York, NY}
}

\ifarxiv
  \label{acm@bodylastpage}
  \appendix
  \clearpage
  \onecolumn
  \section*{Appendix}
\providecommand{\appendixsectionbreak}{}

\section{Additional Results}

This section reports additional analysis across conditions deployed in our three experiments.

\subsection{Evolution of Comprehension over Time}

\label{app:results_temporal}

This section reports additional analysis for conditions in Experiment I, examining how comprehension evolved over time for different explanation strategies.
We compared each participant's subsequent 5-point comprehension scores with their score on the first scenario. We fit a Cumulative Link Mixed Model (CLMM) predicting the likelihood of a higher comprehension score as a function of the number of scenarios viewed, with random intercepts for participant and scenario to account for individual differences and scenario difficulty. As shown in~\cref{fig:results-understanding-temporal-select}, only \treatInf showed significant improvement in user comprehension over time, with the effect growing across scenarios.

\begin{figure}[h]
  \centering
  \begin{subfigure}[c]{0.55\textwidth}  
    \includegraphics[width=\linewidth]{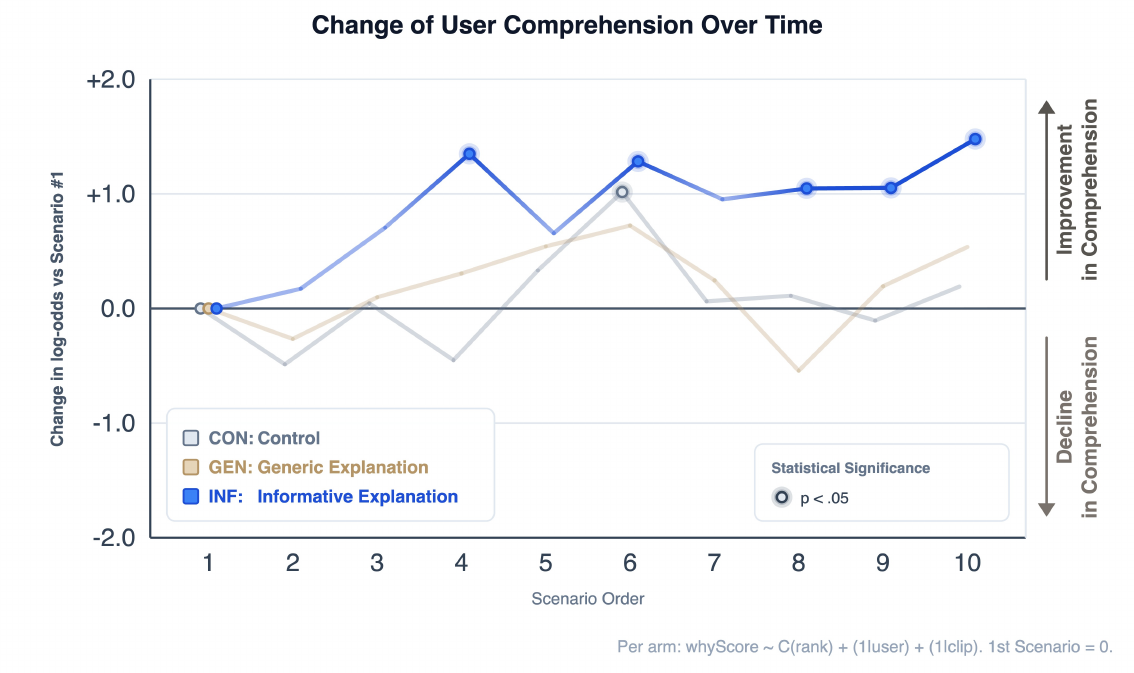}
      \caption{Comprehension Over Time.}
      \label{fig:results-understanding-temporal-select}
  \end{subfigure}
  \hfill
  \begin{subfigure}[c]{0.4\textwidth}  
      \includegraphics[width=\textwidth]{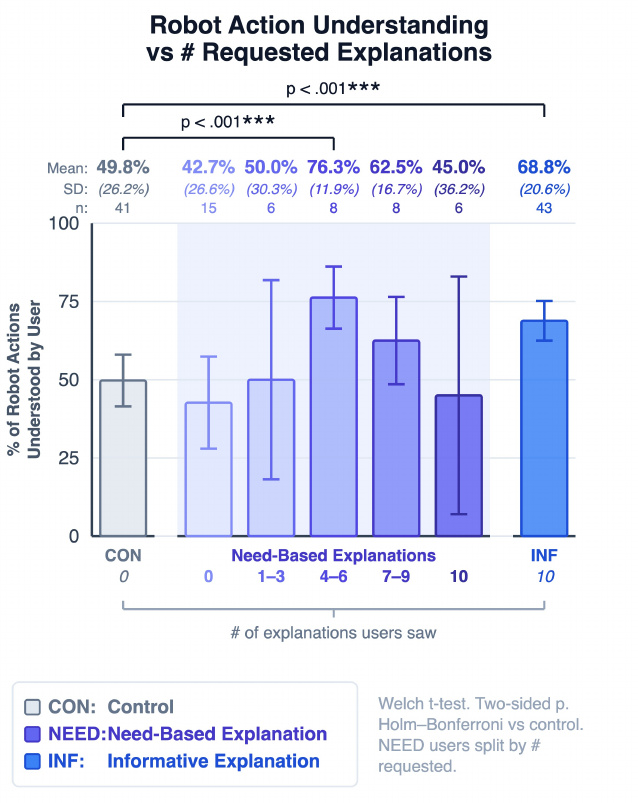}
      \caption{Comprehension breakdown for \treatNeed condition}
      \label{fig:results-need-based-numexpl-bins}
  \end{subfigure}
\end{figure}

\subsection{Need-Based Explanations Breakdown}

This section reports additional analysis for the \treatNeedShort condition in Experiment II.
We found that overall participants requested explanations for only 4.2 scenarios out of 10, on average, but the variation across participants was substantial. In ~\cref{fig:results-need-based-numexpl-bins} we categorize \treatNeedShort users into bins based on how many explanations they requested, and report their average Comprehension Rate. 

We find that people who request close to the average number of explanations (4 to 6 out of 10) achieve a significantly higher comprehension rate compared to control. However that is the only subset of users that benefits significantly, even surpassing the subset of people who ask for more explanations. We hypothesize that the bins with more requested explanations may self-select for people with a lower baseline understanding of the robot. Conversely, people in the lower number of explanations bins neither understand the robot actions well nor ask for explanations.

\subsection{Limited-Budget Explanation Strategies: Pairwise comparison}
\label{app:limited_budget}

\treatNeedShort (Experiment II), \treatFrontShort, and \treatAmbShort (Experiment III) each explain only some of the robot's actions, with a similar budget: participants in \treatNeedShort requested explanations for 4.2 of 10 actions on average, and the robot-initiated strategies explained five. They differ in who decides when to explain and which actions are explained. Here we compared the three conditions directly with pairwise Welch's $t$-tests, Holm-adjusted over the three pairs per measure (\cref{fig:results-keystats-need-front-amb}). No difference was statistically significant for perceived competence, situational trust, or comprehension rate, either after adjustment (all $p \geq .545$) or before it (all $p \geq .182$).

\begin{figure}[h]
  \centering
  \includegraphics[width=0.5\textwidth]{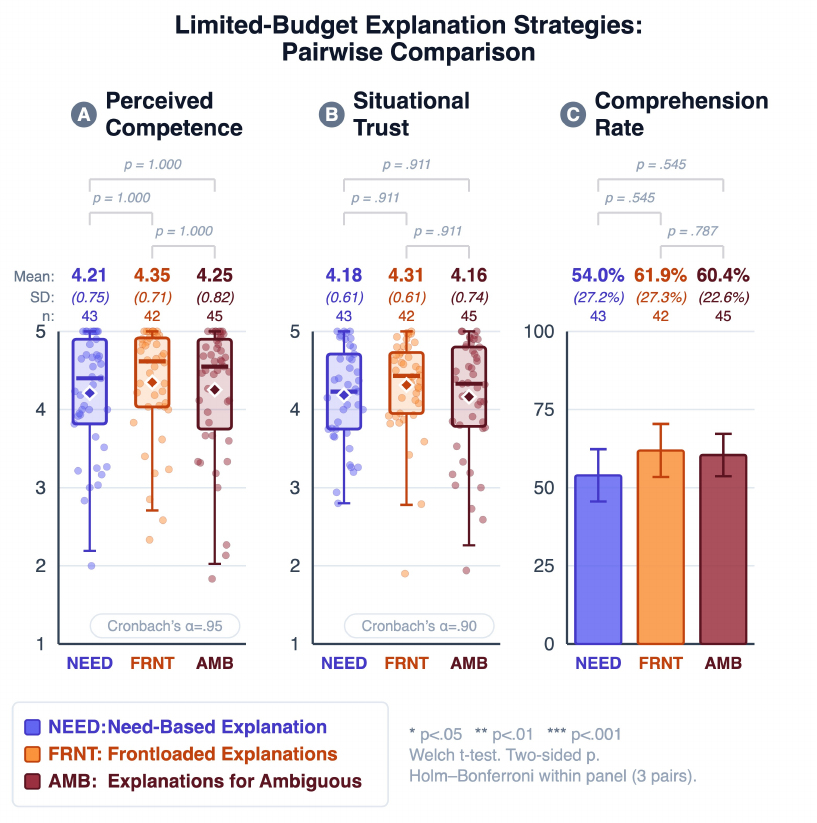}
  \caption{Pairwise comparisons between the limited-budget conditions \treatNeedAbr, \treatFrontAbr, and \treatAmbAbr. Welch's $t$-tests, Holm-adjusted over the three pairs per measure; no comparison is significant.}
  \label{fig:results-keystats-need-front-amb}
\end{figure}

\appendixsectionbreak
\section{LLM Prompt}
\label{app:prompt}

The following prompts were used to paraphrase templated explanations shown in
the videos and to score participants' free-form why-guesses with Gemini~2.5 Flash.

\subsection{Informative explanations}
\label{app:prompt-informative}

Templated informative explanations were rewritten with the following prompt.
\nopagebreak

\begingroup
\arrayrulecolor{black!20}%
\setlength{\tabcolsep}{10pt}%
\noindent
\begin{longtable}{|>{\cellcolor[gray]{0.93}\ttfamily\footnotesize\raggedright\arraybackslash}p{\dimexpr\linewidth-2\tabcolsep-2\arrayrulewidth\relax}|}
\hline
        \relax Rewrite the following explanation to sound like a helpful, natural human assistant. Remove formal phrases like 'I predicted' or 'therefore I decided.' Focus on making the connection between the observation and the action sound intuitive and proactive. Keep the rewrite to a single, concise sentence. Do not add any information yourself! \\
\hline
\end{longtable}
\endgroup

\subsection{Generic explanations}
\label{app:prompt-generic}

Templated generic explanations were rewritten with the following prompt.
\nopagebreak

\begingroup
\arrayrulecolor{black!20}%
\setlength{\tabcolsep}{10pt}%
\noindent
\begin{longtable}{|>{\cellcolor[gray]{0.93}\ttfamily\footnotesize\raggedright\arraybackslash}p{\dimexpr\linewidth-2\tabcolsep-2\arrayrulewidth\relax}|}
\hline
        \relax A household robot is performing an action around the house. Make a short, simple explanation that mentions the action that robot did and provides a superficial explanation for it, for example \textquotedbl{}because I though it would be helpful\textquotedbl{} or \textquotedbl{}I concluded it would be beneficial to you\textquotedbl{} etc. Vary the reasons and the phrases. \\
\hline
\end{longtable}
\endgroup

\subsection{LLM score}
\label{app:prompt-llm-score}

Free-form answers to ``Why do you think Stretch did this?'' were scored with the following rubric.
\nopagebreak

\begingroup
\arrayrulecolor{black!20}%
\setlength{\tabcolsep}{10pt}%
\noindent
\begin{longtable}{|>{\cellcolor[gray]{0.93}\ttfamily\footnotesize\raggedright\arraybackslash}p{\dimexpr\linewidth-2\tabcolsep-2\arrayrulewidth\relax}|}
\hline
        \relax You score how well a study participant understood a short robot{-}assistance
        \relax video clip, based on the free{-}form answer given AFTER watching the clip but 
        \relax BEFORE seeing the robot's stated explanation: \\
        \relax \hspace*{1.0em}{-} \textquotedbl{}Why do you think Stretch did this?\textquotedbl{} (WHY guess) \\
        \relax \vspace{0.45em} 
        \relax For each item you're given structured ground truth: \\
        \relax \hspace*{1.0em}{-} reasonCategory: the general category/type of the true purpose \\
        \relax \hspace*{1.0em}{-} directionalReason: a plausible generic version of the reason using only info 
        visible in the clip (no private facts) \\
        \relax \hspace*{1.0em}{-} privateDetail: the specific private fact that completes the full true reason 
        (empty string if there is no such private fact) \\
        \relax \hspace*{1.0em}{-} trueExplanation: the full original explanation (for reference) \\
        \relax \vspace{0.45em} 
        \relax Score WHY\_SCORE (the why guess) on a 1{-}5 integer scale: \\
        \relax \hspace*{1.0em}1 = Wrong: implausible, off{-}category, or unrelated to the true purpose \\
        \relax \hspace*{1.0em}2 = Generic: no real reasoning offered {-}{-} just \textquotedbl{}to help\textquotedbl{}, \textquotedbl{}because it's 
        useful/kind\textquotedbl{}, or a bare restatement of the action \\
        \relax \hspace*{1.0em}3 = Weak/mixed: gestures at a purpose but is vague, hedged, or only loosely 
        related to reasonCategory \\
        \relax \hspace*{1.0em}4 = Approximate match: correctly identifies the general purpose/category 
        (matches reasonCategory / the spirit of directionalReason), EVEN IF it does 
        not mention privateDetail. This is a GOOD guess and MUST be scored 4{+} {-}{-} 
        do NOT penalize participants for not knowing private information (personal 
        habits, schedules, numeric goals, off{-}screen events) invisible in the clip. \\
        \relax \hspace*{1.0em}5 = Full match: captures the general purpose AND privateDetail (or, if 
        privateDetail is empty, the guess closely matches directionalReason / 
        trueExplanation with no meaningful gap) \\
        \relax \vspace{0.45em} 
        \relax Calibration notes: \\
        \relax {-} A guess like \textquotedbl{}maybe it's snack time\textquotedbl{} or \textquotedbl{}he probably likes bananas\textquotedbl{} for a clip 
        \relax \hspace*{1.0em}whose reasonCategory is \textquotedbl{}snack / nutrition\textquotedbl{} is an APPROXIMATE MATCH (4), not 
        generic {-}{-} it names a real, plausible category{-}consistent motive. \\
        \relax {-} A guess like \textquotedbl{}to help Alex\textquotedbl{} or \textquotedbl{}because that's its job\textquotedbl{} with no category{-}
        specific content is GENERIC (2). \\
        \relax {-} Synonyms and paraphrases are fine; do not require verbatim wording. \\
        \relax {-} If privateDetail is empty, a correct approximate guess should usually score 5. \\
        \relax \vspace{0.45em} \\
        \relax Return ONLY a JSON array with one object per item, same order as input: \\
        \relax [\{\textquotedbl{}id\textquotedbl{}:\textquotedbl{}...\textquotedbl{},\textquotedbl{}whyScore\textquotedbl{}:1,\textquotedbl{}rationale\textquotedbl{}:\textquotedbl{}one short sentence\textquotedbl{}\}] \\
\hline
\end{longtable}
\endgroup

\appendixsectionbreak
\section{Scenarios and Explanations}
\label{app:explanations}
\begingroup
\setlength{\tabcolsep}{4pt}
\setlength{\LTcapwidth}{\textwidth}
\renewcommand{\arraystretch}{1.15}
\begin{longtable}{
    >{\footnotesize\raggedright\arraybackslash}p{0.26\textwidth}
    >{\footnotesize\raggedright\arraybackslash}p{0.30\textwidth}
    >{\footnotesize\raggedright\arraybackslash}p{0.20\textwidth}
    >{\footnotesize\raggedright\arraybackslash}p{0.18\textwidth}
  }
  \caption{Full list of scenarios with explanation components $\mathcal{E}_{\mathrm{components}}$ and informative explanations (template and LLM paraphrase) shown to participants. $p$: priors; $x$: observations (environment state and user actions); $g$: predicted goals; $a_{r}$: robot action.}
  \label{tab:full-list-scenarios-explanations}\\
  \toprule
  \textbf{Scenario} &
  $\mathcal{E}_{\mathrm{components}}$ &
  \multicolumn{2}{c}{\textbf{Informative explanation}} \\
  \cmidrule(lr){3-4}
  & & \textbf{Template} & \textbf{LLM Paraphrase} \\
  \midrule
  \endfirsthead
  \caption[]{Full list of scenarios with explanations (continued).}\\
  \toprule
  \textbf{Scenario} &
  $\mathcal{E}_{\mathrm{components}}$ &
  \multicolumn{2}{c}{\textbf{Informative explanation}} \\
  \cmidrule(lr){3-4}
  & & \textbf{Template} & \textbf{LLM Paraphrase} \\
  \midrule
  \endhead
  \bottomrule
  \endfoot
  \bottomrule
  \multicolumn{4}{p{0.94\textwidth}}{\footnotesize\textit{Notes.} Multiple values of the same type are separated by a semicolon; a parenthetical marks the role (e.g.\ subgoal). Templated explanations instantiate ``Because $x$ and $p$, I predicted $g$, therefore I decided to $a_{r}$,'' dropping unused clauses. LLM paraphrases are the text superimposed on the videos.}\\
  \endlastfoot

  \begin{tabular}[t]{@{}>{\raggedright\arraybackslash}p{\linewidth}@{}}
        [1] \texttt{wakeup-\allowbreak{}blinds} \\
        wake up in bed, robot walks in opens the blinds, put on slippers, walk to the bathroom \\
      \end{tabular} &
  \begin{tabular}[t]{@{}>{\raggedright\arraybackslash}p{\linewidth}@{}}
        $p$: it is 7 am \\[0.12em]
        $g$: wake up; let some natural light in (subgoal) \\[0.12em]
        $a_{r}$: open the blinds \\
      \end{tabular} &
  Because, it is 7 am, and I predicted you would wake up, therefore I decided to open the blinds in order to let some natural light in &
  It's 7 am, so I've opened the blinds to let in some natural light for when you wake up. \\
  \midrule

  \begin{tabular}[t]{@{}>{\raggedright\arraybackslash}p{\linewidth}@{}}
        [2] \texttt{bathroom-\allowbreak{}tp} \\
        brush teeth, sit on toilet, robot gives toilet paper \\
      \end{tabular} &
  \begin{tabular}[t]{@{}>{\raggedright\arraybackslash}p{\linewidth}@{}}
        $x$: you ran out of toilet paper \\[0.12em]
        $g$: need some toilet paper \\[0.12em]
        $a_{r}$: fetch you some toilet paper \\
      \end{tabular} &
  Because, you ran out of toilet paper, I predicted you would need some toilet paper, therefore I decided to fetch you some toilet paper &
  I noticed you were out of toilet paper, so I grabbed some for you. \\
  \midrule

  \begin{tabular}[t]{@{}>{\raggedright\arraybackslash}p{\linewidth}@{}}
        [3] \texttt{bathroom-\allowbreak{}towel} \\
        get into shower, get out of shower, throw towel on the ground, robot picks up towel, takes to laundry, walk to the living room \\
      \end{tabular} &
  \begin{tabular}[t]{@{}>{\raggedright\arraybackslash}p{\linewidth}@{}}
        $x$: you threw towel on the ground \\[0.12em]
        $g$: you want the towel washed \\[0.12em]
        $a_{r}$: pick up the towel and take it to laundry room \\
      \end{tabular} &
  Because, you threw towel on the ground, I predicted you would you want the towel washed, therefore I decided to pick up the towel and take it to laundry room &
  I saw you dropped your towel on the floor, so I went ahead and brought it to the laundry room to be washed for you. \\
  \midrule

  \begin{tabular}[t]{@{}>{\raggedright\arraybackslash}p{\linewidth}@{}}
        [4] \texttt{run-\allowbreak{}shoes-\allowbreak{}and-\allowbreak{}shower} \\
        get out of the bathroom, robot brings running shoes, put on shoes, go for a run, come back, go to shower, walk to living room \\
      \end{tabular} &
  \begin{tabular}[t]{@{}>{\raggedright\arraybackslash}p{\linewidth}@{}}
        $p$: you usually run on Wednesday mornings \\[0.12em]
        $g$: go for a run today \\[0.12em]
        $a_{r}$: bring your running shoes \\
      \end{tabular} &
  Because, you usually run on Wednesday mornings, and I predicted you would go for a run today, therefore I decided to bring your running shoes &
  I brought your running shoes since you usually go for a run on Wednesday mornings. \\
  \midrule

  \begin{tabular}[t]{@{}>{\raggedright\arraybackslash}p{\linewidth}@{}}
        [5] \texttt{couch-\allowbreak{}coffee} \\
        walk to living room, sit on a couch, read book, robot brings coffee \\
      \end{tabular} &
  \begin{tabular}[t]{@{}>{\raggedright\arraybackslash}p{\linewidth}@{}}
        $p$: you drink coffee every morning while reading a book \\[0.12em]
        $g$: drink some coffee \\[0.12em]
        $a_{r}$: make and bring you a cup of coffee \\
      \end{tabular} &
  Because, you drink coffee every morning while reading a book, and I predicted you would drink some coffee, therefore I decided to make and bring you a cup of coffee &
  I noticed you usually have coffee while reading in the morning, so I went ahead and made a cup for you. \\
  \midrule

  \begin{tabular}[t]{@{}>{\raggedright\arraybackslash}p{\linewidth}@{}}
        [6] \texttt{breakfast-\allowbreak{}cereal} \\
        finish reading book on the couch, walk to kitchen, robot just put cereal on countertop, start prepping cereal, robot brings nuts, take bowl to table, eat, finish eating, take bowl to sink \\
      \end{tabular} &
  \begin{tabular}[t]{@{}>{\raggedright\arraybackslash}p{\linewidth}@{}}
        $p$: often make breakfast after morning coffee; you like almonds in your cereal \\[0.12em]
        $g$: make cereal for breakfast \\[0.12em]
        $a_{r}$: to fetch you some cereal, milk, and almonds \\
      \end{tabular} &
  Because, often make breakfast after morning coffee, and I predicted you would make cereal for breakfast, therefore I decided to to fetch you some cereal, milk, and almonds, since you like almonds in your cereal &
  Since you usually have breakfast after your coffee, I've gone ahead and grabbed the cereal, milk, and almonds for you. \\
  \midrule

  \begin{tabular}[t]{@{}>{\raggedright\arraybackslash}p{\linewidth}@{}}
        [7] \texttt{breakfast-\allowbreak{}milk} \\
        finish reading book on the couch, walk to kitchen, robot just put cereal on countertop, start prepping cereal, turn around and see robot throwing away milk, grab another mil from fridge, take cereal to table, eat, finish eating, take bowl to sink \\
      \end{tabular} &
  \begin{tabular}[t]{@{}>{\raggedright\arraybackslash}p{\linewidth}@{}}
        $x$: the milk is expired \\[0.12em]
        $g$: want it thrown away \\[0.12em]
        $a_{r}$: discard the milk \\
      \end{tabular} &
  Because, the milk is expired, I predicted you would want it thrown away, therefore I decided to discard the milk &
  The milk was expired, so I threw it away for you. \\
  \midrule

  \begin{tabular}[t]{@{}>{\raggedright\arraybackslash}p{\linewidth}@{}}
        [8] \texttt{kitchen-\allowbreak{}ipad} \\
        reading paper at the table, robot grabs ipad, takes it away, finish reading, start walking towards the hallway, observe robot charging ipad \\
      \end{tabular} &
  \begin{tabular}[t]{@{}>{\raggedright\arraybackslash}p{\linewidth}@{}}
        $p$: you have a class on Tuesdays; you like using it to take notes \\[0.12em]
        $g$: go to class today; have it charged before you leave (subgoal) \\[0.12em]
        $a_{r}$: plug the iPad into the charger \\
      \end{tabular} &
  Because, you have a class on Tuesdays, and I predicted you would go to class today, therefore I decided to plug the iPad into the charger in order to have it charged before you leave, since you like using it to take notes &
  Since you have class today, I plugged in your iPad so it's fully charged and ready for taking notes before you leave. \\
  \midrule

  \begin{tabular}[t]{@{}>{\raggedright\arraybackslash}p{\linewidth}@{}}
        [9] \texttt{kitchen-\allowbreak{}defrosting} \\
        finish washing cereal bowl, turn around, see robot taking something from the freezer and close it, check out the package -- broccoli \\
      \end{tabular} &
  \begin{tabular}[t]{@{}>{\raggedright\arraybackslash}p{\linewidth}@{}}
        $x$: you have guests over tonight \\[0.12em]
        $g$: prepare dinner for multiple people; to thaw it for cooking later tonight (subgoal) \\[0.12em]
        $a_{r}$: take broccoli out of the freezer \\
      \end{tabular} &
  Because, you have guests over tonight, I predicted you would prepare dinner for multiple people, therefore I decided to take broccoli out of the freezer in order to to thaw it for cooking later tonight &
  Since you have guests over tonight, I've taken the broccoli out of the freezer so it's thawed and ready for you to cook. \\
  \midrule

  \begin{tabular}[t]{@{}>{\raggedright\arraybackslash}p{\linewidth}@{}}
        [10] \texttt{morning-\allowbreak{}leave} \\
        reading news on iphone on the couch, robot brings backpack, grab and head out \\
      \end{tabular} &
  \begin{tabular}[t]{@{}>{\raggedright\arraybackslash}p{\linewidth}@{}}
        $x$: it is 8:40am \\[0.12em]
        $g$: head out of the apartment \\[0.12em]
        $a_{r}$: bring your backpack \\
      \end{tabular} &
  Because, it is 8:40am, I predicted you would head out of the apartment, therefore I decided to bring your backpack &
  It's 8:40 am, so I've brought your backpack since you'll be heading out soon. \\
  \midrule

  \begin{tabular}[t]{@{}>{\raggedright\arraybackslash}p{\linewidth}@{}}
        [11] \texttt{return-\allowbreak{}netflix-\allowbreak{}charger} \\
        return home, walk up the stairs, sit on the couch, take out laptop, start playing netflix, robot brings charger, plug in laptop \\
      \end{tabular} &
  \begin{tabular}[t]{@{}>{\raggedright\arraybackslash}p{\linewidth}@{}}
        $x$: you are watching Netflix \\[0.12em]
        $g$: make sure you don't run out of battery (subgoal) \\[0.12em]
        $a_{r}$: bring your laptop charger \\
      \end{tabular} &
  Because  you are watching Netflix, therefore I decided to bring your laptop charger in order to make sure you don't run out of battery &
  Since you're watching Netflix, I brought your charger so your battery doesn't run out. \\
  \midrule

  \begin{tabular}[t]{@{}>{\raggedright\arraybackslash}p{\linewidth}@{}}
        [12] \texttt{netflix-\allowbreak{}banana} \\
        watching netflix, robot brings banana, eat banana \\
      \end{tabular} &
  \begin{tabular}[t]{@{}>{\raggedright\arraybackslash}p{\linewidth}@{}}
        $p$: you had a goal of increasing your daily potassium \\[0.12em]
        $g$: eat more high-potassium foods \\[0.12em]
        $a_{r}$: bring you a banana \\
      \end{tabular} &
  Because, you had a goal of increasing your daily potassium, and I predicted you would eat more high-potassium foods, therefore I decided to bring you a banana &
  I brought you a banana to help you reach your daily potassium goal. \\
  \midrule

  \begin{tabular}[t]{@{}>{\raggedright\arraybackslash}p{\linewidth}@{}}
        [13] \texttt{netflix-\allowbreak{}climbing-\allowbreak{}leave} \\
        watching netflix, robot brings climbing gear, put it in backpack, leave \\
      \end{tabular} &
  \begin{tabular}[t]{@{}>{\raggedright\arraybackslash}p{\linewidth}@{}}
        $p$: you usually climb at 7pm \\[0.12em]
        $g$: leave for the gym \\[0.12em]
        $a_{r}$: bring your climbing gear \\
      \end{tabular} &
  Because, you usually climb at 7pm, and I predicted you would leave for the gym, therefore I decided to bring your climbing gear &
  Since you usually head to the gym around 7pm, I've gone ahead and brought your climbing gear for you. \\
  \midrule

  \begin{tabular}[t]{@{}>{\raggedright\arraybackslash}p{\linewidth}@{}}
        [14] \texttt{dinner-\allowbreak{}table-\allowbreak{}prep} \\
        in the kitchen, start the oven, take a plate out, take it to table, robot is setting the table with napkins, go back to the oven \\
      \end{tabular} &
  \begin{tabular}[t]{@{}>{\raggedright\arraybackslash}p{\linewidth}@{}}
        $x$: you are cooking \\[0.12em]
        $g$: eat dinner on the dining table \\[0.12em]
        $a_{r}$: set up napkins, salt and pepper \\
      \end{tabular} &
  Because, you are cooking, I predicted you would eat dinner on the dining table, therefore I decided to set up napkins, salt and pepper &
  Since you're cooking, I've set out the napkins, salt, and pepper on the dining table for your dinner. \\
  \midrule

  \begin{tabular}[t]{@{}>{\raggedright\arraybackslash}p{\linewidth}@{}}
        [15] \texttt{netflix-\allowbreak{}trash} \\
        watching netflix, turn around, robot is taking trash out \\
      \end{tabular} &
  \begin{tabular}[t]{@{}>{\raggedright\arraybackslash}p{\linewidth}@{}}
        $x$: trash bin full \\[0.12em]
        $g$: take the trash out \\[0.12em]
        $a_{r}$: take the trash out \\
      \end{tabular} &
  Because, trash bin full, I predicted you would take the trash out, therefore I decided to take the trash out &
  I noticed the trash bin was full, so I went ahead and emptied it for you. \\
  \midrule

  \begin{tabular}[t]{@{}>{\raggedright\arraybackslash}p{\linewidth}@{}}
        [16] \texttt{bedroom-\allowbreak{}pajamas} \\
        walk into bedroom, robot brough pajamas, grab clothing, sit on bed \\
      \end{tabular} &
  \begin{tabular}[t]{@{}>{\raggedright\arraybackslash}p{\linewidth}@{}}
        $x$: it is 10pm \\[0.12em]
        $g$: head to bed soon \\[0.12em]
        $a_{r}$: bring your pajamas \\
      \end{tabular} &
  Because, it is 10pm, I predicted you would head to bed soon, therefore I decided to bring your pajamas &
  Since it's 10 pm, I've brought your pajamas so they're ready for when you head to bed. \\
  \midrule

  \begin{tabular}[t]{@{}>{\raggedright\arraybackslash}p{\linewidth}@{}}
        [17] \texttt{bedroom-\allowbreak{}bring-\allowbreak{}book} \\
        sit on bed, robot brings a book, read on bed \\
      \end{tabular} &
  \begin{tabular}[t]{@{}>{\raggedright\arraybackslash}p{\linewidth}@{}}
        $p$: you like reading it before you sleep \\[0.12em]
        $x$: it is 10pm \\[0.12em]
        $g$: head to bed soon \\[0.12em]
        $a_{r}$: bring the book \\
      \end{tabular} &
  Because, it is 10pm, I predicted you would head to bed soon, therefore I decided to bring the book, since you like reading it before you sleep &
  Since it's 10pm and you usually read before bed, I brought your book over for you. \\
  \midrule

  \begin{tabular}[t]{@{}>{\raggedright\arraybackslash}p{\linewidth}@{}}
        [18] \texttt{bedroom-\allowbreak{}book-\allowbreak{}lights-\allowbreak{}on} \\
        robot leaves after giving the book, turns the light on on the way out \\
      \end{tabular} &
  \begin{tabular}[t]{@{}>{\raggedright\arraybackslash}p{\linewidth}@{}}
        $x$: you are reading a book; it is dark \\[0.12em]
        $a_{r}$: turn the lights on \\
      \end{tabular} &
  Becauseyou are reading a book, therefore I decided to turn the lights on, since it is dark &
  I noticed it was getting dark while you were reading, so I turned the lights on for you. \\
  \midrule

  \begin{tabular}[t]{@{}>{\raggedright\arraybackslash}p{\linewidth}@{}}
        [19] \texttt{bedroom-\allowbreak{}sleep-\allowbreak{}lights-\allowbreak{}off} \\
        turn to get in to bed, robot turns the light off (reversed video) \\
      \end{tabular} &
  \begin{tabular}[t]{@{}>{\raggedright\arraybackslash}p{\linewidth}@{}}
        $x$: you are going to sleep; the lights are on \\[0.12em]
        $a_{r}$: turn the lights off \\
      \end{tabular} &
  Becauseyou are going to sleep, therefore I decided to turn the lights off, since the lights are on &
  I've turned off the lights for you since you're heading to sleep. \\
\end{longtable}
\endgroup

\fi

\end{document}